\documentclass[letterpaper]{article} %
\usepackage{aaai2027}  %
\usepackage[hyphens]{url}  %
\usepackage{graphicx} %
\usepackage{natbib}  %
\usepackage{caption} %
\usepackage{subcaption} %
\usepackage{amsmath} %
\usepackage{amssymb} %
\usepackage{tabularx} %
\usepackage{amsfonts} %
\usepackage{cleveref} %
\usepackage{array}
\usepackage{colortbl}
\usepackage{makecell}
\usepackage{multirow}
\usepackage{afterpage}
\usepackage{graphicx}

\usepackage{tikz}
\usetikzlibrary{calc}  %
\usepackage{calc}

\newcolumntype{C}{>{\centering\arraybackslash}m{1.45cm}} %

\usepackage{booktabs}

\title{DIFF-AE: Filling the Detail Gap in Visual Tokenizers with Diffusion Decoding}
\author{
    Xikang Guan\textsuperscript{\rm 1},
    Zheng Gu\textsuperscript{\rm 2},
    Jing Huo\textsuperscript{\rm 1}\corresponding,
    Yanqi Bao\textsuperscript{\rm 3}\thanks{Project leader.},
    Gege Yuan\textsuperscript{\rm 4}
}
\affiliations{
    \textsuperscript{\rm 1}School of Computer Science, Nanjing University\\
    \textsuperscript{\rm 2}Guangdong Provincial Key Laboratory of Visual Media and Multidimensional Intelligence, CSSE, Shenzhen University\\
    \textsuperscript{\rm 3}Horizon Robotics\\
    \textsuperscript{\rm 4}Xi'an Jiaotong University\\
    xikangguan@smail.nju.edu.cn, guzheng@szu.edu.cn, huojing@nju.edu.cn,\\
    yanqibao1997@gmail.com, gegeyuan@stu.xjtu.edu.cn
}

\begin{document}

\maketitle

\begin{abstract}
    Visual tokenizer plays a critical role in modern generative pipelines, as its reconstruction quality effectively determines the upper bound of overall generation performance. However, widely used KL-VAEs still suffer from reconstruction artifacts, which our spectral analysis attributes to a pronounced mid–high-frequency reconstruction gap. To address this, we propose DIFF-AE, which replaces the KL-VAE decoder with a diffusion model. Our theoretical and empirical analyses show that, for KL-VAEs, the effective sensitivity to different frequency components scales roughly linearly with their spectral energy, favoring high-energy low-frequency components and underemphasizing low-energy mid–high-frequency ones. In contrast, diffusion decoding is roughly logarithmic, saturating within high-energy low-frequency components while preserving sensitivity in low-energy mid–high-frequency components, thereby effectively balancing spectral emphasis and bridging the mid–high-frequency reconstruction gap. To exploit the full potential of stepwise diffusion decoding, we propose a diffusion-step-aware LPIPS loss (t-LPIPS) that emphasizes global perceptual coherence in early denoising steps and suppresses LPIPS-induced high-frequency perturbations in later steps. We further structure the latent space via a diffusion-step-aware Vision Foundation alignment loss (t-VF), optimizing the latent structure while avoiding over-regularization of fine details. On 256×256 ImageNet, DIFF-AE achieves superior reconstruction fidelity while maintaining comparable downstream generation performance, and demonstrates greater potential for fine-grained downstream visual manipulation tasks.
    {{The project page is \url{https://xxkkxxx.github.io/DIFF-AE-Project-Page/}.}}
\end{abstract}

\section{Introduction}
\label{sec:intro}

\begin{figure}
    \centering
    \includegraphics[width=1\linewidth]{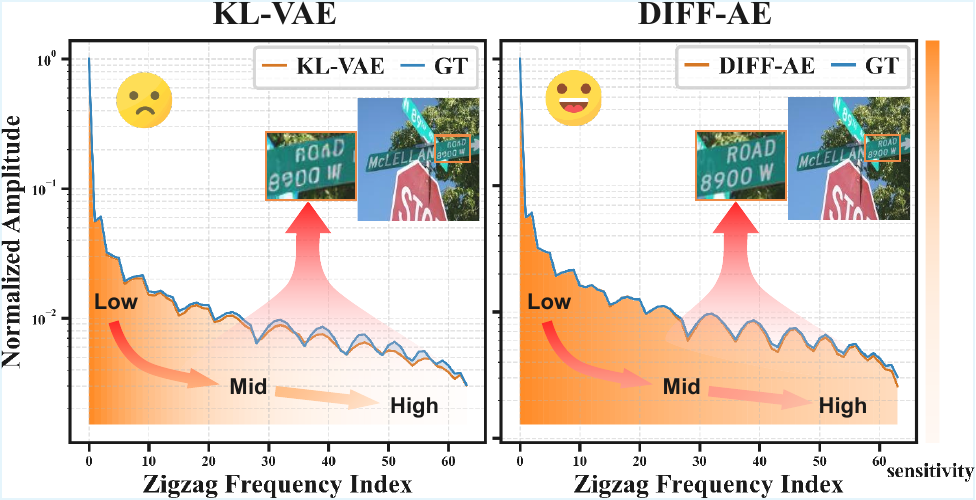}
    \caption{\textbf{KL-VAE vs. DIFF-AE.} The curves show image frequency profiles, with color intensity indicating the model’s sensitivity across frequency bands. KL-VAE emphasizes low frequencies, yet a clear mid-to-high-frequency gap persists. In contrast, DIFF-AE yields a more balanced spectrum and bridges this gap.}
    \label{fig:klvsdiff}
    \vspace{-20pt}
\end{figure}
Recent generative models typically follow a two-stage paradigm~\cite{peebles2023scalable, rombach2022high}. In the first stage, a visual tokenizer compresses raw images into a compact latent space; in the second stage, a generative model is trained in this latent space. The performance of these visual tokenizers, particularly their reconstruction capabilities, plays a crucial role in determining the overall quality upper bound of the generation pipeline~\cite{hansen2025learnings, yao2025reconstruction}. Recent works~\cite{zhang2025both, cao2026tilted,liu2026improving,wang2026decq} further demonstrate that the reconstruction fidelity of visual tokenizers plays a crucial role in downstream scalable and controllable visual generation tasks~\cite{guan2026agentic, zhu2024zero}. In practice, KL-VAE–based methods have become the predominant choice as visual tokenizers in two-stage diffusion-based latent generative pipelines~\cite{peebles2023scalable, rombach2022high}. 

\newlength{\leftbox}
\setlength{\leftbox}{\textwidth}      %

\newlength{\colgap}
\setlength{\colgap}{1pt}              %

\newlength{\groupgap}                 %
\setlength{\groupgap}{10pt}
\newlength{\groupgapMore}
\setlength{\groupgapMore}{\groupgap}%
\addtolength{\groupgapMore}{-\colgap}

\newlength{\colw}                     %
\setlength{\colw}{(\leftbox - 9\colgap - 2\groupgapMore)/10}

\newlength{\imgH}
\setlength{\imgH}{1\colw}          %

\newlength{\imgsep}  \setlength{\imgsep}{1pt}   %
\newlength{\capsep}  \setlength{\capsep}{1.5pt}   %

\newlength{\labH}
\begingroup
  \scriptsize
  \setlength{\labH}{2\baselineskip}   %
\endgroup

\newlength{\sepA} \setlength{\sepA}{4\colw + 3.5\colgap + 0.5\groupgapMore}   %
\newlength{\sepB} \setlength{\sepB}{7\colw + 6.5\colgap + 1.5\groupgapMore}   %

\newlength{\ctrA} \setlength{\ctrA}{2\colw + 1.5\colgap}                      %
\newlength{\ctrB} \setlength{\ctrB}{5.5\colw + 5\colgap + \groupgapMore}      %
\newlength{\ctrC} \setlength{\ctrC}{8.5\colw + 8\colgap + 2\groupgapMore}     %

\newcommand{\grouplabelA}{\textbf{(a) KL-VAE and GAN loss}}
\newcommand{\grouplabelB}{\textbf{(b) DIFF-AE and LPIPS loss}}
\newcommand{\grouplabelC}{\textbf{(c) DIFF-AE and VF loss}}

\newcommand{\iconraise}{0.20ex}
\newcommand{\icon}[2][1em]{%
  \raisebox{-\iconraise}{\includegraphics[height=#1]{#2}}%
}

\newcommand{\smallimg}[1]{%
  \includegraphics[width=\colw,height=\imgH,keepaspectratio=false]{images/fre/#1}%
}

\newcommand{\colthree}[4]{%
  \begin{subfigure}[t]{\colw}
    \centering
    \smallimg{#2}\par\vspace{\imgsep}%
    \smallimg{#3}\par\vspace{\imgsep}%
    \smallimg{#4}\par\vspace{\capsep}%
    \parbox[t][\labH][c]{\colw}{\centering\scriptsize #1}%
  \end{subfigure}\hspace*{\colgap}\ignorespaces
}
\newcommand{\colthreeLast}[4]{%
  \begin{subfigure}[t]{\colw}
    \centering
    \smallimg{#2}\par\vspace{\imgsep}%
    \smallimg{#3}\par\vspace{\imgsep}%
    \smallimg{#4}\par\vspace{\capsep}%
    \parbox[t][\labH][c]{\colw}{\centering\scriptsize #1}%
  \end{subfigure}\ignorespaces
}

\begin{figure*}[t]
  \centering
  \begin{tikzpicture}
    \node (grid) [inner sep=0] {%
      \begin{minipage}{\leftbox}
        \centering
        \colthree{Ground Truth}{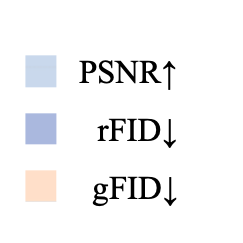}{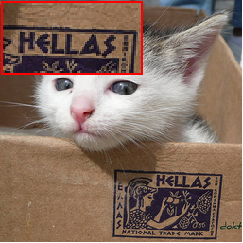}{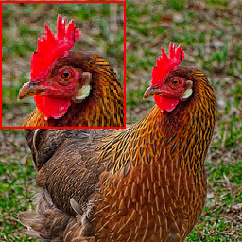}%
        \colthree{KL-VAE\\ w/ GAN}{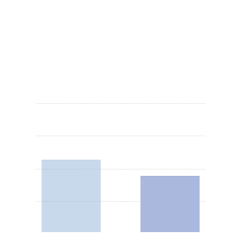}{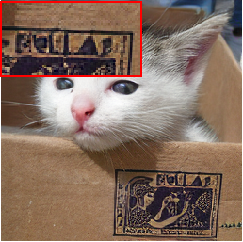}{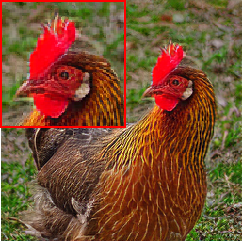}%
        \colthree{KL-VAE\\ w/o GAN}{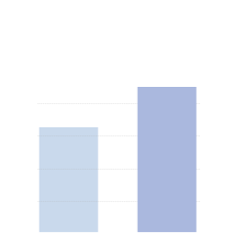}{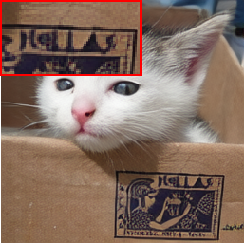}{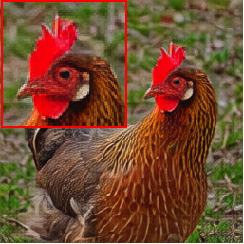}%
        \colthree{$\rightarrow$~Enc~\icon{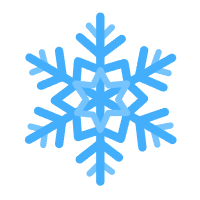}~Dec~\icon{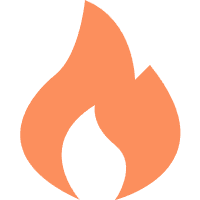}\\ w/ GAN}{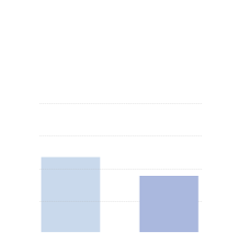}{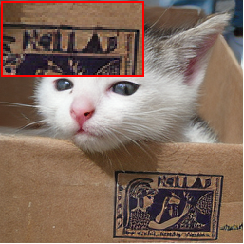}{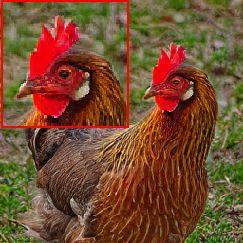}%
        \hspace*{\groupgapMore}%
        \colthree{DIFF-AE\\ w/o LPIPS}{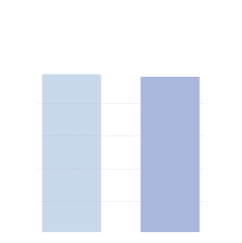}{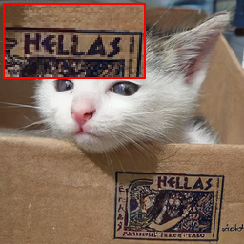}{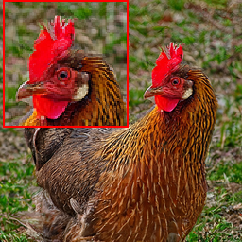}%
        \colthree{DIFF-AE\\ w/ LPIPS}{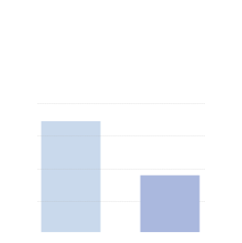}{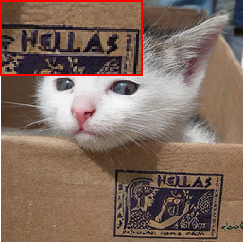}{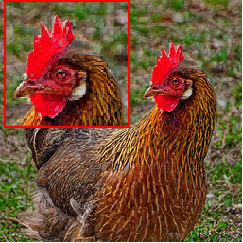}%
        \colthree{DIFF-AE\\ w/ t-LPIPS}{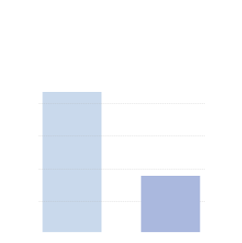}{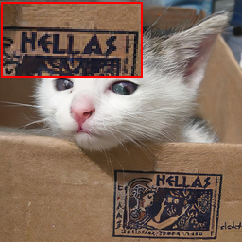}{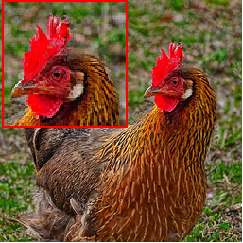}%
        \hspace*{\groupgapMore}%
        \colthree{DIFF-AE\\ w/o VF}{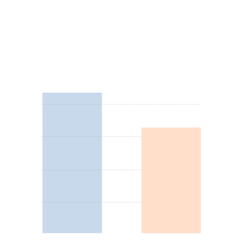}{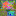}{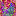}%
        \colthree{DIFF-AE\\ w/ VF}{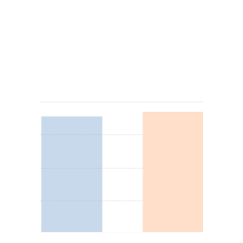}{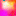}{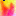}%
        \colthreeLast{DIFF-AE\\ w/ t-VF}{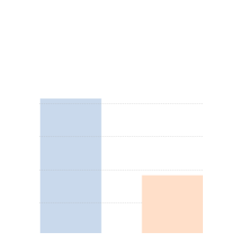}{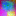}{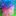}%
      \end{minipage}
    };

    \tikzset{groupsep/.style={
      draw=black!30, line width=0.35pt, dash pattern=on 2pt off 2pt, line cap=round
    }}
    \draw[groupsep]
      ($([xshift=\sepA]grid.north west)!0.20!([xshift=\sepA]grid.south west)$) --
      ($([xshift=\sepA]grid.north west)!0.90!([xshift=\sepA]grid.south west)$);
    \draw[groupsep]
      ($([xshift=\sepB]grid.north west)!0.20!([xshift=\sepB]grid.south west)$) --
      ($([xshift=\sepB]grid.north west)!0.90!([xshift=\sepB]grid.south west)$);

    \node[anchor=north, yshift=-2.2ex] at ([xshift=\ctrA]grid.south west) {\scriptsize \grouplabelA};
    \node[anchor=north, yshift=-2.2ex] at ([xshift=\ctrB]grid.south west) {\scriptsize \grouplabelB};
    \node[anchor=north, yshift=-2.2ex] at ([xshift=\ctrC]grid.south west) {\scriptsize \grouplabelC};
  \end{tikzpicture}

  \captionsetup{skip=0pt}
  \caption{\textbf{Effects of Different Losses in KL-VAE and DIFF-AE.}
(a) The GAN loss in KL-VAEs improves perceptual quality but compromises reconstruction fidelity and is not uniformly faithful to the ground truth. (b) Within DIFF-AE, naively adding LPIPS following the KL-VAE recipe improves perceptual quality but lowers fidelity, whereas t-LPIPS achieves both high perceptual quality and strong reconstruction fidelity.
(c) Naively adding vanilla VF reveals a localized concentration of information in the latent space and degrades generation, whereas t-VF instead leads to more structured latent distributions without localized concentration of information.}
  \label{fig:fre}
  \vspace{-12pt}
\end{figure*}

However, reconstructions from widely adopted KL-VAEs still exhibit persistent inconsistencies in fine-grained details, particularly in structured visual regions.
To further investigate this discrepancy, we visualize the frequency profiles of the original and reconstructed images (see Fig.~\ref{fig:klvsdiff}), from which we observe that KL-VAE reconstructions align with the ground truth at low frequencies, yet \textbf{a pronounced gap emerges at mid-to-high frequencies}, indicating that KL-VAE favors low-frequency components while struggling to model higher frequencies.

In contrast to KL-VAE decoders that model all frequencies of the image simultaneously, diffusion models inherently follow a low-to-high frequency modeling process~\cite{dieleman2024spectral, ddpm, song2020denoising}. Their stepwise denoising mechanism naturally aligns with the progressive recovery of image frequencies. Motivated by this observation, we adopt a diffusion-based decoder with the aim of closing the mid-to-high-frequency gap in KL-VAE reconstructions. Unlike prior work~\cite{chen2025diffusion, liu2025dgae, vallaeys2025ssdd} that replace KL-VAE decoders with diffusion primarily motivated by the generative modeling capabilities of diffusion models, emphasizing perceptual enhancement, we focus on improving reconstruction fidelity. Through theoretical analyses (Sec.~\ref{sec:why}), we find that, for KL-VAEs, the effective loss contribution of a frequency band \(f\) scales approximately linearly with its spectral energy \(S_x(f)\), which biases learning toward low-frequency components with larger energy and easier approximation. In contrast, for a diffusion-based decoder, this dependence is roughly logarithmic---\textbf{saturating within high-energy low-frequency components while preserving sensitivity in low-energy mid–high-frequency ones}---yielding a more balanced emphasis across the spectrum. Consistent with this analysis, adopting a diffusion decoder bridges the mid–high-frequency gap and improves fine-grained details (see Fig.~\ref{fig:klvsdiff} and Sec.~\ref{sec:why}). In addition, we observe that the GAN loss in KL-VAEs is not uniformly faithful to the ground truth (see Fig.~\ref{fig:fre} (a)), whereas diffusion decoder optimizes a maximum-likelihood objective~\cite{chen2025diffusion} and thereby naturally sidesteps the need for GAN loss.

Given the high-frequency sensitivity of diffusion decoders, we introduce a diffusion-step-aware scheme that adapts objectives originally designed for KL-VAEs to diffusion decoders, allowing them to better exploit stepwise diffusion decoding. For perceptual quality, LPIPS offers clear improvements to KL-VAE while preserving fidelity; however, naively adding LPIPS to DIFF-AE erodes fidelity (see Fig.~\ref{fig:fre} (b)), as LPIPS-induced high-frequency perturbations conflict with high-frequency reconstruction in late denoising steps. We therefore propose a diffusion-step-aware LPIPS loss (t-LPIPS) that assigns larger weights to early denoising steps to strengthen global perceptual coherence and gradually decreases the weights at later steps to suppress LPIPS-induced high-frequency perturbations. For the latent-space structure, 
the Vision Foundation alignment loss (VF loss)~\cite{yao2025reconstruction}, as applied to KL-VAEs, aligns latent representations with pretrained vision foundation models to improve latent-space structure. However, directly integrating VF loss into DIFF-AE is ineffective: latent-space visualizations reveal localized information concentration (see Fig.~\ref{fig:fre} (c)). This arises because the VF-induced tendency to smooth latent structure conflicts with high-frequency reconstruction in late denoising steps. {{To address this, we extend our diffusion-step-aware scheme
to VF loss, yielding t-VF loss: we adaptively balance the
VF gradient against the flow-matching gradient at each
sampled timestep, imposing stronger relative alignment
in early denoising steps to optimize the latent structure
and relaxing it in later steps to avoid localized
concentration.}}

Extensive experiments on ImageNet~\cite{imgnet} demonstrate that DIFF-AE achieves superior reconstruction fidelity with comparable reconstruction perceptual quality and downstream generation quality. We further conduct a simplified image-editing experiment via direct latent-space manipulation, revealing its greater potential for fine-grained downstream visual manipulation tasks. Furthermore, since the peak signal-to-noise ratio (PSNR) is tolerant to blurriness and reconstruction Fr\'echet Inception Distance (rFID)~\cite{heusel2017gans} to high-frequency perturbations, we conduct a user study to complement these objective metrics. The study indicates that DIFF-AE achieves superior detail consistency and overall quality.
Our main contributions are summarized as follows:

\begin{itemize}
    \item We provide a theoretical and empirical analysis showing that diffusion-based autoencoders effectively bridge the mid–high-frequency reconstruction gap in widely used KL-VAEs, and we propose DIFF-AE to realize this advantage for reconstruction fidelity.
    
    \item We introduce a diffusion-step-aware scheme applied to LPIPS and VF losses to resolve their mismatch with the mid–high-frequency sensitivity of diffusion decoders.
    
    \item On 256×256 ImageNet, DIFF-AE achieves superior reconstruction fidelity while maintaining comparable generation quality, and demonstrates greater potential for downstream scalable and controllable visual generation tasks. 
\end{itemize}

\section{Related Work}

\subsection{Image Tokenizers}
Image tokenizers compress images into a compact latent space on which generative models are trained. Autoregressive models~\cite{vqgan,han2024infinity} operate on discrete latents obtained by replacing the KL regularization with vector quantization~\cite{vqgan,li2024imagefolder,nvidia2025cosmos,razavi2019generating}, while diffusion models~\cite{peebles2023scalable,podell2024sdxl,karras2024analyzing} are typically trained on continuous latents~\cite{rombach2022high}. 
Recent work improves reconstruction quality at a fixed spatial compression ratio~\cite{dcae,he2020momentum,dai2023emu,sd3,hacohen2024ltx,tian2024reducio,opensora,nvidia2025cosmos,yu2025frequency} and aligns latent spaces with pretrained models to strengthen semantic representation~\cite{yao2025reconstruction,he2021masked,chen2025softvq,xu2025exploring,xiong2025gigatok}. More recently, several studies~\cite{kouzeliseq, skorokhodov2025improving, lin2023catch, zhou2025alias} explore frequency-domain perspectives to further improve KL-VAEs. In contrast, our approach leverages the inherent stability of diffusion decoding, avoiding heavy architectural tuning and GAN-induced instability.

\subsection{Diffusion Autoencoders}
Early efforts~\cite{pandey2022diffusevae,preechakul2022diffusion,bachmann2025flextok,shi2022divae,xu2024disco} leveraged the stochastic denoising process to enhance reconstruction quality, but did not yet connect explicitly to the latent diffusion modeling (LDM) framework. Subsequent studies~\cite{hoogeboom2023high,birodkar2024samplecompress,yang2023lossy,careil2023towards,pernias2024wrstchen} adopted diffusion decoders in compression settings, replacing or augmenting deterministic decoders to model the distribution of realistic reconstructions. More recent work~\cite{chen2025diffusion,liu2025dgae,vallaeys2025ssdd} exploits the generative strength of diffusion to remove the GAN loss from KL-VAEs, mitigating instability; in particular,~\cite{chen2025diffusion} shows these models are scalable and straightforward to train using only a diffusion loss,  and, at the cost of adding additional LPIPS and GAN losses, can be competitive to similarly-sized VAEs~\cite{zhao2024eps_vae,sargent2025flow}. To address the sampling cost of multi-step diffusion decoders, DALL·E 3~\cite{betker2023improving} and SSDD~\cite{vallaeys2025ssdd} distill the diffusion decoder to a single step, achieving efficiency comparable to KL-VAEs. In contrast to prior work that emphasizes diffusion’s generative modeling, we study diffusion decoders from a reconstruction perspective. Empirically and theoretically, we find diffusion decoders offer clear advantages for reconstruction fidelity.

\section{Why Diffusion Decoders?}
\label{sec:why}

\begin{figure}
    \centering
    \includegraphics[width=1\linewidth]{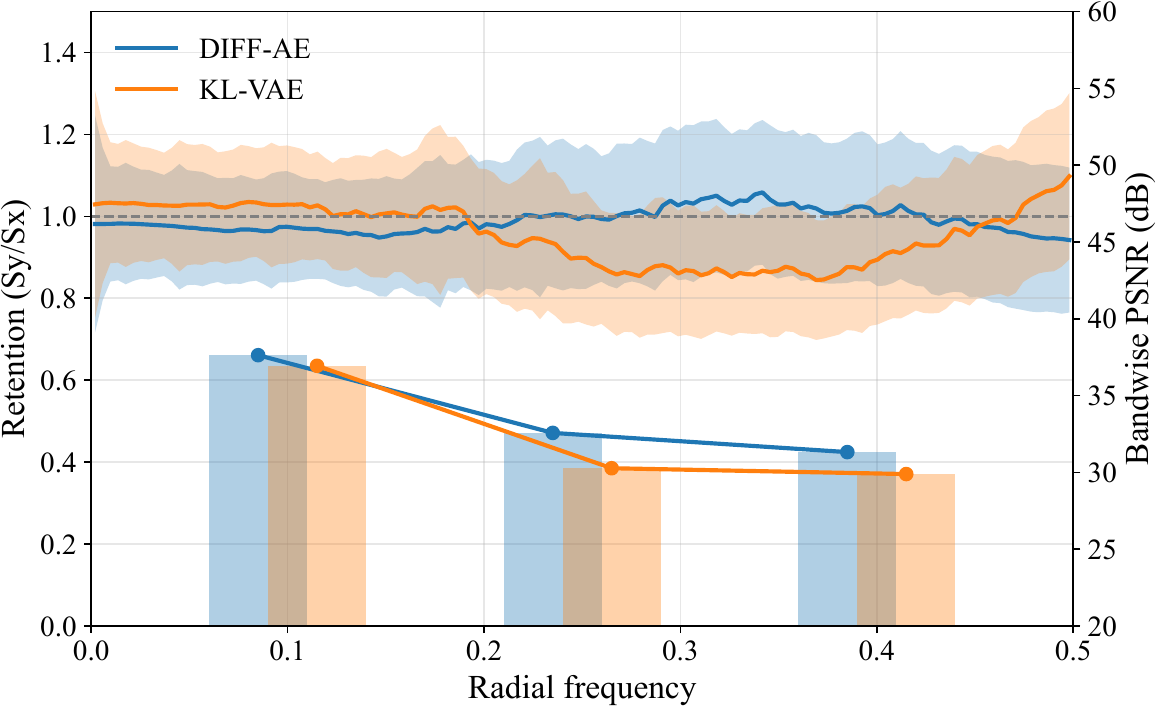}
    \vspace{-16pt}
    \caption{\textbf{Radial Energy Retention and Bandwise PSNR.} 
    We jointly visualize the radial energy retention curves and bandwise PSNR of the reconstructed images.
    KL-VAE exhibits reduced retention and lower PSNR in the mid-to-high frequency ranges. In contrast, DIFF-AE maintains higher retention across all frequency bands and achieves consistently superior PSNR.
    }
    \label{fig:ret}
    \vspace{-6pt}
\end{figure}

To study the fundamental differences between KL-VAEs and diffusion-based autoencoders, we take KL-VAE and our proposed DIFF-AE as representative architectures and analyze them from a reconstruction perspective.
\subsubsection{Empirical Analysis.} 
Fig.~\ref{fig:fre} (a) shows that KL-VAE reconstructions still exhibit persistent inconsistencies in fine-grained details, especially in structured regions such as text and regular textures. Specifically, we first train a KL-VAE with L2 and LPIPS losses, then freeze the encoder and fine-tune the decoder with an additional GAN loss. The results remain nearly identical to those of the original training recipe, indicating that the GAN loss mainly acts as a conditional generative prior—improving perceptual quality at the cost of fidelity, as it pushes the decoded image distribution closer to the real image distribution but is not uniformly faithful to the original images.

To further investigate the origin of these differences, we analyze the reconstruction results of different models from the frequency-domain perspective. 
We quantify these differences by computing the radial energy retention curves and the bandwise PSNR of the reconstructed images (see Fig.~\ref{fig:ret}). In the low-frequency region, KL-VAE and DIFF-AE are comparable in both retention and bandwise PSNR. However, in the mid-to-high-frequency range, KL-VAE shows a pronounced drop in radial energy retention, and its bandwise PSNR increasingly lags behind that of DIFF-AE.

\begin{figure*}[t] 
    \centering
    \includegraphics[width=1\linewidth]{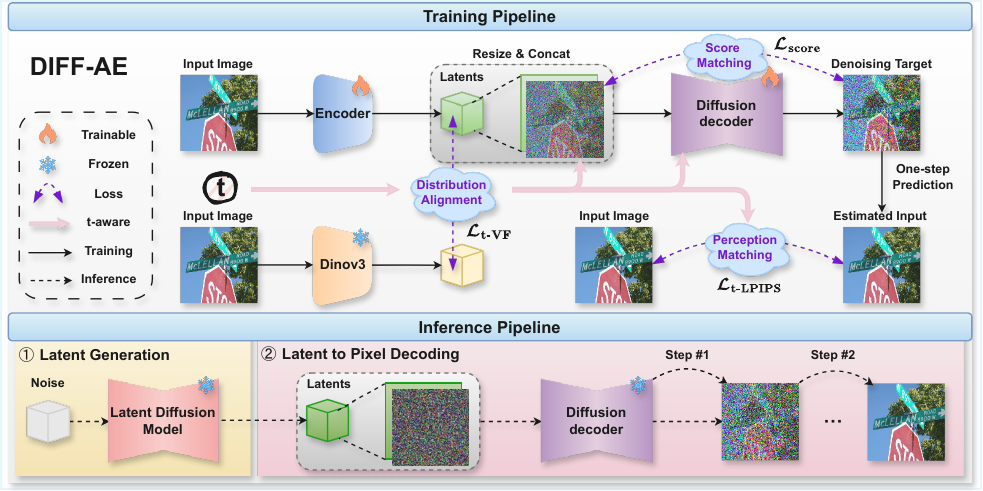}
    \caption{\textbf{DIFF-AE.} 
    During training, the encoder $E$ compresses the input image $x$ from pixel space into a compact latent representation $z$. 
    We then apply forward-diffusion noise to the ground-truth image $x$ at a randomly sampled timestep $t \in [0, T]$, obtaining the noisy image $\hat{x}_{t}$. 
    The diffusion network $D$ takes both $\hat{x}_{t}$ and $z$ as inputs and is optimized with flow-matching (score matching), VF (distribution alignment), and LPIPS (perceptual matching) losses. 
    During inference, a meaningful latent $z$ is first obtained from the generative stage of the latent diffusion model. 
    We then sample Gaussian noise $\varepsilon \sim \mathcal{N}(0, 1)$ and run the reverse diffusion process conditioned on $z$ to progressively denoise and reconstruct the final image in pixel space.
    }
    \label{fig:frame1}
    \vspace{-12pt}
\end{figure*} 

\subsubsection{Theoretical Analysis.} 
To further substantiate our empirical findings and interpret the observed frequency behavior, we conduct a theoretical analysis comparing the sensitivity to different frequency bands in images between the KL-VAE and diffusion-based autoencoder. A detailed derivation, including the assumptions and scope of the analysis, is provided in Appendix~\ref{app:theory}.

For the KL-VAE, we adopt a frequency-domain analysis under a wide-sense-stationary (WSS) approximation and apply Parseval’s identity. Under this formulation, the contribution of each frequency component $f$ to the reconstruction loss scales linearly with its spectral energy $S_x(f)$, expressed as
\begin{equation}
\mathcal{L}_{\mathrm{VAE}}(f) \propto S_x(f).
\end{equation}
This result implies the reconstruction loss encourages the model to prioritize high-energy low-frequency components.

For DIFF-AE, we derive the objective based on the definition of the signal-to-noise ratio (SNR). The diffusion objective at timestep $t$ can be simplified as
\begin{equation}
\label{eq:snrt}
\mathcal{L}_{t} = \frac{1}{2}\big(\mathrm{SNR}(t-1) - \mathrm{SNR}(t)\big)
\mathbb{E}\big[\|\hat{x}_{\theta}(x_t,t) - x_0\|^2\big].
\end{equation}
Following Wiener’s optimal filtering theory, the minimum mean squared error (MSE) for a single frequency component at timestep $t$ can be expressed as
\begin{equation}
\mathrm{MSE}_{t}^{*}(f) = \frac{S_x(f)}{1 + \mathrm{SNR}(t)\,S_x(f)}.
\end{equation}
Taking the continuous-time limit, the discrete summation over timesteps in \cref{eq:snrt} can be viewed as a Riemann integral along the SNR axis. Integrating over all timesteps yields the overall frequency-domain weighting:
\begin{equation}
\mathcal{L}_{\mathrm{diff}}(f) \propto 
\int_{\mathrm{SNR}_{\min}}^{\mathrm{SNR}_{\max}} 
\frac{S_x(f)}{1 + \mathrm{SNR}\cdot S_x(f)} \, d\mathrm{SNR}.
\end{equation}
Solving the integral yields a logarithmic dependence on $S_x(f)$:
\begin{equation}
\mathcal{L}_{\mathrm{diff}}(f)
\propto \log\!\big(1 + c\,S_x(f)\big), \quad c \simeq \mathrm{SNR}_{\max}.
\end{equation}

This logarithmic relationship indicates a ``saturation at low frequencies'' and ``sensitivity at high frequencies'' behavior, effectively balancing the model’s reconstruction weighting across the entire frequency spectrum. 
In practice, as shown in Fig.~\ref{fig:klvsdiff}, diffusion decoders preserve fine details more faithfully than KL-VAE and bridge the mid--high-frequency gap in KL-VAE, confirming the theoretical findings.

\section{DIFF-AE}
\label{sec:meme}

\subsection{Architecture}

The encoder $E$ follows the KL-VAEs and compresses the input image $x$ in pixel space into a compact latent representation $z$. Unlike KL-VAEs that reconstruct directly via convolutional upsampling, we feed the latent representation $z$ as a condition to a diffusion decoder $D$ to model the distribution $p(x\mid z)$, as follows:
\begin{equation}
p_{0}(\hat{x}\mid z)
= p(x_{T}) \prod_{t=1}^{T} p_{0}\!\left(\hat{x}_{t-1}\mid \hat{x}_{t}, z\right).
\end{equation}
Specifically, the latent representation $z$ is upsampled via nearest-neighbor interpolation to the same resolution as $\hat{x}_{t}$ and concatenated with $\hat{x}_{t}$ along the channel dimension to form the network input $[\hat{x}_{t}; z]$. During training, we apply forward-diffusion noise to the ground-truth image $x$ at a randomly sampled timestep $t \in [0,T]$ to obtain the noisy image $\hat{x}_{t}$. The diffusion network $D$ takes both $\hat{x}_{t}$ and $z$ as inputs and is optimized with the carefully designed objective (see Sec.~\ref{sec:t-loss}). At inference, given $z$, we first sample Gaussian noise $\varepsilon \sim \mathcal{N}(0,1)$ and then run the reverse diffusion process conditioned on $z$ to progressively denoise and finally reconstruct an image in pixel space (see Fig.~\ref{fig:frame1}). 

\subsection{Objectives}
\label{sec:t-loss}

We adopt the Rectified Flow formulation, which introduces a specific time-dependent transformation to ensure that the trajectory between data and noise evolves linearly in space. Formally,
\begin{equation}
\label{eq:straight}
x_t \;=\; (1-t)\,x_0 \;+\; t\,\varepsilon, 
\end{equation}
where $\varepsilon \sim \mathcal{N}(0,\mathbf{I})$. 

By replacing the standard flow predictor with a network ${D}(x_t, t, z)$ that injects the encoder output $z$ into the target, the training objective becomes
\begin{equation}
\label{eq:fm_obj}
 \mathcal{L}_{\text{score}}^{t} = \big\| {D}(x_t, t, z) - (\varepsilon - x_0) \big\|^{2}.
\end{equation}
The gradient along the trajectory, $\varepsilon - x_0$, is deterministic and is commonly referred to as the velocity. 

In principle, a flow matching loss allows the diffusion decoder to model the reconstruction in a maximum-likelihood sense without any additional losses, in practice the capacity of neural networks is limited. We therefore still employ the LPIPS perceptual loss to improve perceptual quality. Because the diffusion decoder is trained via a flow matching objective rather than by directly emitting images, we adapt LPIPS so that it is consistent with score-based training. Following~\cite{chen2025diffusion, vallaeys2025ssdd, zhao2024eps_vae}, during training the model predicts the clean image in one step as
\begin{equation}
\label{eq:x0_pred}
\hat{x}_0 \;=\; x_t \;-\; t \cdot D(x_t, t, z),
\end{equation}
where $D$ denotes the predicted velocity. We compute the perceptual loss between the prediction $\hat{x}_0$ and the ground-truth image $x_0$ at every time step, thereby providing perceptual feedback supervision.
\paragraph{Diffusion-step-aware scheme.}
However, as observed in Fig.~\ref{fig:fre} (b), while LPIPS improves the perceptual quality of reconstructions, parts of the high-frequency information become inconsistent, especially for regular visual structures. We attribute this to the heuristic nature of LPIPS, which matches deep network features of the reconstructed image: it works well for random textures (e.g., grass) but may be insufficiently accurate for structured details (e.g., text, fa\c{c}ades).

To mitigate the negative impact of LPIPS on high-frequency fidelity, we adopt a diffusion-step-aware scheme. In the early denoising steps—when the decoder primarily reconstructs global structure—we assign larger LPIPS weights to strengthen global perceptual coherence. As denoising proceeds, we gradually reduce the weight, especially in the final steps, to suppress LPIPS-induced high-frequency perturbations and better preserve fine details.
\begin{equation}
\label{eq:lpips}
\mathcal{L}_{\text{t-LPIPS}}^{t} = \alpha_t \left\| \psi(x_0) - \psi\big(x_t - t \cdot D(x_t, t, z)\big) \right\|_2^2,
\end{equation}
where $\alpha_t$ denotes the perceptual weight across denoising timesteps, referred to as t-LPIPS, which measures the contribution of each timestep to the overall perceptual consistency. $\psi(\cdot)$ represents the pretrained VGG network.

\par\begingroup
Beyond reconstruction fidelity, a well-structured latent
space is crucial for downstream generation. Direct VF
regularization \cite{yao2025reconstruction} can induce
localized information concentration (Fig.~\ref{fig:fre}(c)),
which we attribute to a conflict between VF-induced
latent smoothing and fine-detail reconstruction in late
denoising steps. We therefore extend our diffusion-step-aware
scheme to VF loss (t-VF) by balancing its gradient strength
relative to the flow-matching objective across denoising
timesteps.

Let $\mathcal{L}_{\text{VF}}(z,\phi(x_0))$ denote the
timestep-independent base alignment loss, where $\phi(x_0)$
represents features extracted from a frozen vision foundation
model. We define the alignment objective at step $t$ as
\begin{equation}
\begin{gathered}
\mathcal{L}_{\text{t-VF}}^t
    = \beta_t w_{\text{adaptive}}(t)
       \mathcal{L}_{\text{VF}}(z,\phi(x_0)), \\
w_{\text{adaptive}}(t)
    = \frac{
        \|\nabla_{\theta_E}\mathcal{L}_{\text{score}}^t\|_2
    }{
        \|\nabla_{\theta_E}\mathcal{L}_{\text{VF}}\|_2
    },
\end{gathered}
\label{eq:vf-step}
\end{equation}
where $\theta_E$ denotes the parameters of the encoder's
last convolutional layer. The adaptive weight matches the
gradient magnitudes of VF and flow matching at each sampled
timestep, while $\beta_t$ modulates their relative strength
across denoising timesteps. We assign larger $\beta_t$ to
earlier, noisier states (i.e., larger $t$ in the forward
noising process; see Eq.~\ref{eq:straight}) to strengthen
latent-space alignment, and gradually decrease it at later
denoising steps to avoid over-regularizing fine details.
The base VF loss and details of adaptive gradient balancing
are provided in Appendix~\ref{app:vf-loss}.
\par\endgroup

Concretely, we evaluated three diffusion-step-aware weighting schemes for $\alpha_t$ and $\beta_t$---linear, cosine, and exponential---to control their evolution along the denoising trajectory. The exponential schedule gave the best performance, defined as
\begin{equation}
\alpha_{\mathrm{exp}}(t)=\beta_{\mathrm{exp}}(t)=\frac{e^{-k(1-t)}-e^{-k}}{1-e^{-k}},\qquad k>0.
\label{eq:lpips-exp-inc}
\end{equation}
With $k{=}4$, this schedule achieves the best trade-off between perceptual quality and fine-detail fidelity.

Therefore, our final training objective combines the denoising score matching loss, the step-aware perceptual loss and the step-aware alignment loss, and is defined as follows:
\begin{equation}
\label{eq:final_loss}
\mathcal{L}_{\text{final}} = \lambda_1 \mathcal{L}_{\text{score}} + \lambda_2 \mathcal{L}_{\text{t-LPIPS}} + \lambda_3 \mathcal{L}_{\text{t-VF}},
\end{equation}
where $\lambda_1$, $\lambda_2$ and $\lambda_3$ are weighting coefficients.

\section{Experiments}
\label{sec:exp}

\par\begingroup
In this section, our goal is to demonstrate the fidelity advantages of using diffusion as the tokenizer decoder. By leveraging the t-LPIPS and t-VF losses, we improve reconstruction fidelity while maintaining comparable perceptual quality. Due to page limitations, we report the most informative metrics, while additional results are provided in Appendices~\ref{app:frequency_analysis} and~\ref{app:qualitative_comparisons}.
\par\endgroup

\newcommand{\pairboxwidth}{0.95\columnwidth} %
\newcommand{\imghsmall}{0.295\linewidth}      %
\newcommand{\imgh}{0.31\linewidth}           %

\captionsetup{font=small}
\captionsetup[sub]{font=small}

\newcolumntype{C}[1]{>{\centering\arraybackslash}p{#1}} %

\begin{table}[t]
\centering
\footnotesize
\setlength{\tabcolsep}{3pt} %
\renewcommand{\arraystretch}{1.05}

\begin{tabular}{l|C{10mm}|C{12mm}|ccc}
    \toprule
    \multirow{2}{*}{\textbf{Tokenizer}} &
    \multirow{2}{*}{\parbox[c]{10mm}{\raggedright\textbf{Params}}} &
    \multirow{2}{*}{\textbf{Latent}} &
    \multicolumn{3}{c}{\textbf{Metrics}} \\
    \cmidrule(lr){4-6}
    & & & \textbf{rFID}$\downarrow$ & \textbf{PSNR}$\uparrow$ & \textbf{SSIM}$\uparrow$ \\
    \midrule

    \rowcolor{blue!8}\multicolumn{6}{c}{\textbf{Continuous Autoencoder}} \\
    \cmidrule(lr){1-6}
    SD\text{-}VAE          & 47M  & f8c4     & 0.61 & 26.04 & 0.834 \\
    SDXL\text{-}VAE        & --   & f8c4     & 0.82 & 26.20 & 0.744 \\
    LiteVAE                & 53M  & f8c4     & 0.87 & 24.11 & 0.750 \\
    EQ\text{-}VAE          & 47M  & f8c4     & 0.82 & 25.95 & --    \\
    AF\text{-}VAE          & 47M  & f8c4     & 1.00 & 25.53 & --    \\
    Qwen\text{-}VAE$^{\dagger}$ & 73M  & f8c16 & --   & 33.42 & --    \\
    Qwen\text{-}VAE        & 73M  & f8c16    & 0.36 & 31.74 & --    \\
    DC\text{-}AE           & 323M & f64c128  & 0.77 & 23.93 & 0.766 \\
    SoftVQ                 & 176M & \(64\times 32\)  & 0.61 & 22.97 & 0.739 \\
    TexTok                 & 176M & \(256\times 32\) & 0.69 & 24.38 & 0.645 \\
    MAETok                 & 176M & \(128\times 32\) & 0.48 & 23.61 & 0.763 \\
    VAVAE                  & 40M  & f16c32   & 0.28 & 26.30 & 0.846 \\
    RAE                    & --   & f16c768  & 0.57 & 18.94 & --    \\
    SVG                    & 43M  & f16c392  & 0.65 & 23.89 & --    \\

    \cmidrule(lr){1-6}
    \rowcolor{blue!8}\multicolumn{6}{c}{\textbf{Diffusion Decoder}} \\
    \cmidrule(lr){1-6}
    SSDD (M)               & 48M  & f8c4    & 0.42 & 24.83 & 0.760 \\
    \(\varepsilon\)\text{-}VAE\text{-}SD (M)
                           & 49M  & f8c4    & 0.47 & 27.65 & 0.841 \\
    DITO\text{-}XL         & 553M & f8c4    & 0.78 & 24.10 & 0.706 \\
    \rowcolor{yellow!8}DIFF\text{-}AE
                           & 50M  & f8c4    & 0.42 & 28.99 & 0.850 \\
    \rowcolor{yellow!8}DIFF\text{-}AE
                           & 50M  & f8c16   & 0.19 & 32.97 & --    \\
    \rowcolor{yellow!8}DIFF\text{-}AE (1 step)
                           & 50M  & f16c32  & 0.32 & 29.43 & 0.863 \\
    \rowcolor{yellow!8}DIFF\text{-}AE
                           & 50M  & f16c32  & 0.29 & 29.83 & 0.886 \\
    \bottomrule
\end{tabular}

\caption{\textbf{Reconstruction Comparison across Tokenizers.} DIFF-AE achieves superior reconstruction fidelity with different latent settings while maintaining comparable perceptual quality; distilling multi-step decoding to a single step yields only a slight drop in reconstruction quality. All methods are trained and evaluated on ImageNet-1K by default. $\dagger$: \textit{trained on a larger dataset in the original paper.}}
\label{tab:tokenizer_obj_comparison}

\vskip -0.1in
\vspace{-8pt}
```

\end{table}

\subsection{Setup}

\subsubsection{Implementation Details.}
For the encoder, we adopt the VQGAN~\cite{vqgan} encoder backbone in DIFF-AE. For the decoder, we use a U-Net architecture following~\cite{vallaeys2025ssdd}. The latent produced by the encoder is upsampled via nearest-neighbor interpolation and concatenated channel-wise with $x_t$. Empirically, we set $\lambda_1=1$ and $\lambda_2=0.8$, where $\lambda_3$ follows the setting in~\cite{yao2025reconstruction}. The decoder sampling and distillation strategies follow~\cite{vallaeys2025ssdd}. Unless otherwise specified, the number of sampling steps is set to 8, and the latent representation is configured with a 16× spatial downsampling factor and 32 channels (f16c32). Dinov3~\cite{simeoni2025dinov3} is used as the vision foundation model in our t-VF loss. For the downstream generative model, we use DiT~\cite{peebles2023scalable} and LightningDiT~\cite{yao2025reconstruction}. {{Further implementation details are provided in Appendix~\ref{app:exp_setup}.}}

\subsubsection{Evaluation Protocol.}
For tokenizer evaluation, we report rFID~\cite{heusel2017gans}, structural similarity index (SSIM), and PSNR on the $256\times256$ ImageNet~\cite{imgnet} validation set. We take rFID as the primary perceptual quality metric and PSNR as the primary fidelity metric for reconstruction. To compensate for limitations of purely objective metrics---PSNR is tolerant of blur and rFID is tolerant of high-frequency perturbations---we conduct a user study comparing our method with open-source baselines. Human raters assess Detail Consistency (DEC) and Overall Quality (OVQ), both scaled to $[0,10]$ with higher being better, and full details are provided in Appendix~\ref{app:user_study}. For generation performance, we report gFID, with and without classifier-free guidance (CFG)~\cite{ho2021classifier}. Unless otherwise specified, all metrics are computed over 50k ImageNet validation images.

\subsection{Reconstruction and Generation}
\label{sec:comparison}

\setlength{\leftbox}{\columnwidth}   %

\setlength{\colgap}{1pt}             %

\setlength{\colw}{(\leftbox-4\colgap)/5} %

\newlength{\imgheight}
\setlength{\imgheight}{0.16\textheight}  %

\newcommand{\coltwo}[3]{%
  \begin{subfigure}[t]{\colw}
    \centering
    \includegraphics[width=\linewidth,height=\imgheight,keepaspectratio]{#2}\par\vspace{0pt}%
    \includegraphics[width=\linewidth,height=\imgheight,keepaspectratio]{#3}\par\vspace{-1pt}%
    \parbox{\linewidth}{\centering\scriptsize #1}%
  \end{subfigure}\hspace*{\colgap}\ignorespaces
}

\newcommand{\coltwoend}[3]{%
  \begin{subfigure}[t]{\colw}
    \centering
    \includegraphics[width=\linewidth,height=\imgheight,keepaspectratio]{#2}\par\vspace{0pt}%
    \includegraphics[width=\linewidth,height=\imgheight,keepaspectratio]{#3}\par\vspace{-1pt}%
    \parbox{\linewidth}{\centering\scriptsize #1}%
  \end{subfigure}%
}

\begin{figure}[t]
  \centering
  \begin{tikzpicture}
    \node (grid) [inner sep=0] {%
      \begin{minipage}{\leftbox}
        \centering
        \coltwo{Ground Truth}{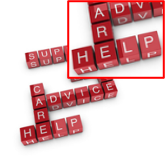}{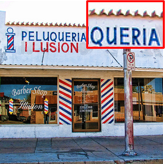}%
        \coltwo{SD-VAE}{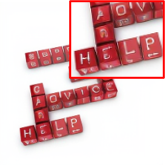}{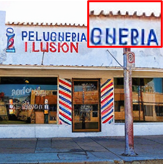}%
        \coltwo{SSDD}{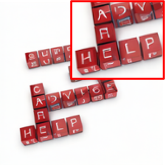}{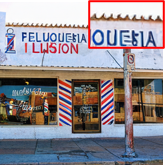}%
        \coltwo{VAVAE}{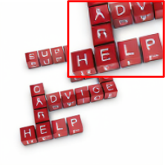}{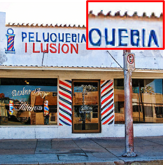}%
        \coltwoend{DIFF-AE}{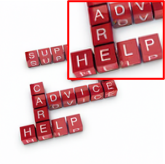}{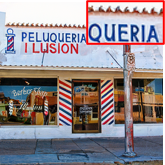}%
      \end{minipage}
    };
  \end{tikzpicture}
  \captionsetup{skip=3pt}
  \caption{\textbf{Qualitative Reconstruction Results of Different Models.}
  We present reconstruction images from a subset of models with better reconstruction performance.}
  \label{fig:twobyfive}
\end{figure}

\begin{table}[t]
    \centering
    \small
    \footnotesize
    \setlength{\tabcolsep}{7pt}

    \vskip -0.1in
    \begin{tabular}{l|c|c|c c}
        \toprule
        \textbf{Tokenizer} & \textbf{D Params} & \textbf{Latent} & \textbf{DEC}$\uparrow$ & \textbf{OVQ}$\uparrow$ \\
        \midrule
        SD\text{-}VAE   & 47M  & f8c4     & 5.131 & 5.589 \\
        DC\text{-}AE    & 323M & f64c128  & 4.306 & 4.722 \\
        SoftVQ          & 176M & $64\times32$ & 4.061 & 4.506 \\
        RAE             & -   & f16c768  & 3.647 & 4.056 \\
        SSDD(demo)            & 48M  & f8c4     & 5.172 & 5.536 \\
        VAVAE           & 40M  & f16c32   & 5.692 & 6.003 \\
        \rowcolor{yellow!8}DIFF\text{-}AE & 50M  & f16c32   & 6.600 & 6.856 \\
        \bottomrule
    \end{tabular}
    \caption{\textbf{User-study comparison.} DIFF-AE ranks first in detail consistency and overall visual quality, indicating reconstructions that better accord with human perception.}
    \label{tab:tokenizers-sub}
    \vspace{-10pt} %
\end{table}

\textbf{Reconstruction.} As summarized in Tab.~\ref{tab:tokenizer_obj_comparison},  DIFF-AE attains an rFID of 0.29, matching the best VAVAE~\cite{yao2025reconstruction}, and lifts PSNR from 26.30 to 29.83. For a fair comparison in terms of latent capacity, we also evaluate DIFF-AE under an f8c4 latent configuration. In this setting, aligning the latents with vision foundation model representations becomes difficult, so we report results for DIFF-AE without the t-VF loss. Even under this configuration, DIFF-AE achieves higher reconstruction fidelity than competing methods with the same latent setting, while maintaining comparable perceptual quality. For a fair comparison in terms of inference cost, we follow the distillation strategy of~\cite{vallaeys2025ssdd} to distill multi-step decoding into a single-step decoder, which results in only a slight degradation in reconstruction quality. The distillation procedure and computational efficiency results are provided in Appendices~\ref{app:distillation_details} and~\ref{app:efficiency}.

In the user study (see Tab.~\ref{tab:tokenizers-sub}), DIFF-AE ranks first for detail consistency and overall visual quality, indicating closer agreement with human judgments. Qualitative visual comparisons (see Fig.~\ref{fig:twobyfive}) further show that DIFF-AE reconstructions better match the original images in high-frequency details, particularly in structured visual regions. 
Overall, these results indicate that DIFF-AE delivers high-fidelity reconstructions without compromising perceptual quality.

\begin{table}[t]
\centering
\footnotesize
\setlength{\tabcolsep}{1.5pt}

\begin{tabular}{l l c c c}
    \toprule
    \textbf{Tokenizer} & \textbf{Method} & \textbf{Params} &
    \makecell[c]{\textbf{gFID}\\[-2pt]\textbf{w/o CFG} $\downarrow$} &
    \makecell[c]{\textbf{gFID}\\[-2pt]\textbf{w/ CFG}  $\downarrow$} \\
    \midrule

    \rowcolor{blue!8}\multicolumn{5}{c}{\textbf{Continuous Autoencoder}} \\
    \cmidrule(lr){1-5}
    SD\text{-}VAE        & MaskDiT        & 675M & 5.69 & 2.28 \\
    SD\text{-}VAE        & DiT            & 675M & 6.92 & 2.27 \\
    SD\text{-}VAE        & SiT            & 675M & 6.44 & 2.06 \\
    EQ\text{-}VAE        & SiT+REPA       & 675M & 5.90 & 1.70 \\
    TexTok               & DiT            & 675M & --   & 1.46 \\
    Qwen\text{-}VAE      & DiT            & 675M & --   & --   \\
    DC\text{-}AE         & SiT            & 675M & 7.47 & 2.41 \\
    SoftVQ               & SiT            & 675M & 5.35 & 1.86 \\
    MAETok               & LightningDiT   & 675M & 2.21 & 1.73 \\
    VAVAE                & LightningDiT   & 675M & 2.17 & 1.35 \\
    RAE                  & DiT            & 675M & 1.51 & 1.13 \\
    SVG                  & SVG\text{-}SiT & 675M & 3.36 & 1.92 \\

    \cmidrule(lr){1-5}
    \rowcolor{blue!8}\multicolumn{5}{c}{\textbf{Diffusion Decoder}} \\
    \cmidrule(lr){1-5}
    SSDD (M)             & DiT            & 675M & 14.56 & 6.89 \\
    DITO\text{-}XL       & DiT            & 675M & 6.23  & --   \\
    \(\varepsilon\)\text{-}VAE\text{-}SD (M)
                          & DiT            & 675M & 9.39  & --   \\
    DGAE                 & DiT            & 675M & 10.41 & --   \\
    \rowcolor{yellow!8}DIFF\text{-}AE
                          & DiT            & 675M & 3.57  & 1.94 \\
    \rowcolor{yellow!8}DIFF\text{-}AE (1 step)
                          & LightningDiT   & 675M & 3.14  & 1.89 \\
    \rowcolor{yellow!8}DIFF\text{-}AE
                          & LightningDiT   & 675M & 3.11  & 1.78 \\
    \bottomrule
\end{tabular}
\caption{\textbf{Generation Performance across Models under Different Tokenizers.} Our system surpasses all prior diffusion-decoder tokenizers and most KL-VAE-based tokenizers; methods with explicit vision foundation regularization, such as MAETok, VAVAE, and RAE, are slightly ahead, as discussed in Sec.~\ref{sec:discuss}.}
\label{tab:gen_comparison}
\vskip -0.1in

\end{table}

\textbf{Generation.} On ImageNet, we extract latents with DIFF-AE and train LightningDiT for $600$K iterations. Tab.~\ref{tab:gen_comparison} compares our system with autoregressive and latent-diffusion baselines. Our approach surpasses all prior tokenizers that employ diffusion decoders and the majority of KL-VAE–based tokenizers, although it slightly trails methods that explicitly regularize latents with vision-foundation models---MAETok~\cite{chen2025masked}, VAVAE~\cite{yao2025reconstruction}, and RAE~\cite{zheng2025diffusion}.

\newcolumntype{Y}{>{\centering\arraybackslash}p{0.3cm}}
\begin{table}[t]
\centering
\footnotesize
\setlength{\tabcolsep}{2.0pt}
\renewcommand{\arraystretch}{1.05}

\resizebox{\columnwidth}{!}{%
\begin{tabular}{c c|c c|c c c}
    \toprule
    \textbf{LPIPS} &
    \textbf{t\text{-}LPIPS} &
    \textbf{VF} &
    \textbf{t\text{-}VF} &
    \textbf{PSNR-5k}$\uparrow$ &
    \textbf{rFID-5k}$\downarrow$ &
    \textbf{gFID-10k}$\downarrow$ \\
    \midrule
     &  &  &  & 31.226 & 5.4199 & 16.74 \\
     \checkmark &  &  &  & 27.063 & 2.4049 & 12.32 \\
     & \checkmark &  &  & 30.740 & 2.4058 & 11.94 \\
     & \checkmark & \checkmark &  & 29.001 & 2.6112 & 12.44 \\
    \rowcolor{yellow!8}
     & \checkmark &  & \checkmark & 30.204 & 2.4254 & 9.78 \\
    \bottomrule
\end{tabular}%
}
\caption{\textbf{Ablation of t-LPIPS and t-VF.} Naively applying the KL-VAE recipe by adding LPIPS and GAN is ineffective; the proposed t-LPIPS and t-VF adapt effectively to the diffusion decoder.}
\label{tab:ablation_results}
\vskip -0.1in

\end{table}

\begin{figure}[t]
    \centering
    \captionsetup{skip=3pt}
    \includegraphics[width=\linewidth]{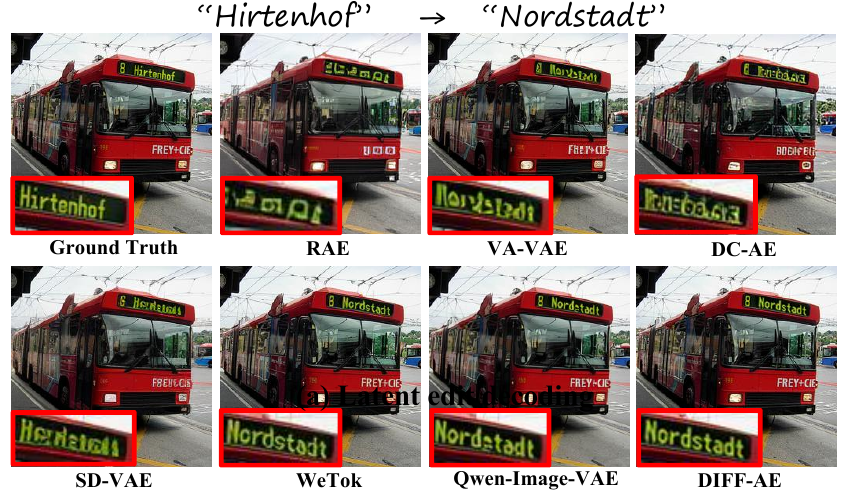}
    \caption{\textbf{Latent Edit Decoding.} We conducted a simplified image-editing experiment using direct latent-space manipulation, and observed that DIFF-AE yields the most faithful results.}
    \label{fig:appvf}
    \vspace{-5pt}
\end{figure}

\begin{table}[t]
    \centering

    \begin{tabular}{l|c|c|c}
        \toprule
        \textbf{Model} & \textbf{Edge-F1}$\uparrow$
        & \textbf{Chamfer Dist.}$\downarrow$
        & \textbf{Edge-L1}$\downarrow$ \\
        \midrule
        SD-VAE     & 0.769 & 3.23 & 0.204 \\
        RAE     & 0.714 & 3.86 & 0.214 \\
        VAVAE   & 0.785 & 2.94 & 0.196 \\
        SVG   & 0.742 & 3.36 & 0.209 \\
        \rowcolor{yellow!8}
        DIFF-AE & \textbf{0.796} & \textbf{2.82} & \textbf{0.193} \\
        \bottomrule
    \end{tabular}
    \caption{\textbf{Controlled generation comparison.}}
    \label{tab:controlled_generation}
    \vspace{-12pt}
\end{table}

\subsection{Ablations of the Diffusion-Step-Aware Scheme}

We ablate the proposed t-LPIPS and t-VF losses to quantify how different formulations affect reconstruction and generation. We also provide a deeper look at their underlying mechanisms. As reported in Tab.~\ref{tab:ablation_results}, for LPIPS loss, vanilla LPIPS improves perceptual quality but degrades fidelity, with PSNR-5k dropping from 31.226 to 27.063. Visual comparisons in Fig.~\ref{fig:fre}(b) further show reduced detail consistency and occasional hallucinated fine structures relative to the no-LPIPS baseline. In contrast, t-LPIPS maintains perceptual quality without sacrificing fidelity. For VF loss, naively adding vanilla VF degrades downstream generation performance. Latent visualizations (see Fig.~\ref{fig:fre}) reveal localized concentration of information in latents. In contrast, t-VF mitigates this concentration, yields more structured latents, and improves downstream generation performance. {{Additional average-weight-matched ablations support a contribution from timestep-dependent weighting beyond overall loss scaling (Appendix~\ref{app:ablations}).}}
\subsection{Discussion and Advantage in Downstream Task}
\label{sec:discuss}

We view the remaining gap in unconditional generation as expected. Compared with VAVAE~\cite{yao2025reconstruction} and RAE~\cite{zheng2025diffusion}, DIFF-AE retains richer high-frequency structure in its latent space (visualizations are provided in Appendix~\ref{app:latent}). This stems from diffusion decoding, which reconstructs across the full frequency spectrum (Sec.~\ref{sec:why}) and thereby encourages the encoder to preserve more fine-grained image information. While VAVAE and RAE primarily improve latent-space learnability for generative modeling, DIFF-AE is therefore better suited to control-sensitive downstream tasks requiring faithful detail preservation. Recent studies~\cite{zhang2025both, cao2026tilted,wang2026decq,liu2026improving} suggest that autoencoder-induced condition drift can limit condition alignment in controllable diffusion, highlighting the importance of reconstruction fidelity for controllable generation. We validate it through both direct latent-space editing and Canny-conditioned generation: DIFF-AE produces the most faithful edits in Fig.~\ref{fig:appvf} and achieves the highest Edge-F1 together with the lowest Chamfer distance and Edge-L1 in Tab.~\ref{tab:controlled_generation}, demonstrating stronger structural consistency and potential for scalable controllable generation.

\section{Conclusion}
\label{sec:concl}
In this work, we revisit visual tokenizers in latent generative pipelines from a frequency-domain perspective and show that widely adopted KL-VAEs suffer from a mid-high-frequency reconstruction gap. From a reconstruction perspective, we provide a theoretical and empirical analysis of KL-VAEs and diffusion-based autoencoders, focusing on their sensitivity to different frequency bands in images. We demonstrate that diffusion decoders offer a more balanced spectral emphasis and effectively bridge the mid–high-frequency gap present in KL-VAEs. Based on these insights, we developed DIFF-AE, which replaces the KL-VAE decoder with a diffusion model. To exploit the full potential of stepwise diffusion decoding, we introduce a diffusion-step-aware scheme applied to LPIPS and VF losses to resolve their mismatch with the high-frequency sensitivity of diffusion decoders. Overall, DIFF-AE bridges the mid-to-high-frequency reconstruction gap of KL-VAEs and provides a high-fidelity visual tokenizer with competitive perceptual quality and downstream generation performance. We hope our work can inspire future research on visual tokenizers.

\section*{Acknowledgements}
This work is supported in part by National Natural Science Foundation of China (62276128, 62192783), Jiangsu Science and Technology Major Project (BG2024031), the Fundamental Research Funds for the Central Universities(KG202514) and the Collaborative Innovation Center of Novel Software Technology and Industrialization and Guangdong Provincial Key Laboratory of Visual Media and Multidimensional Intelligence (2026B1212010012).

\bibliography{aaai2027}

\clearpage
\appendix
\setcounter{secnumdepth}{2}
\section*{Appendix}
In this appendix, we provide additional details that complement the main paper, including theoretical analysis, experimental settings, and extended results.

\section{Theoretical Analysis}
\label{app:theory}

We present a simplified frequency-domain model for comparing
the \textbf{objective-level} spectral weighting induced by the
KL-VAE and diffusion objectives. Our assumptions are introduced symmetrically for both KL-VAE and diffusion, with the aim of placing the two objectives under a common analytical framework. The goal is
to isolate one interpretable mechanism by which they differ
in their dependence on spectral energy rather than to claim an absolute frequency preference for either model. Throughout, we work at the
level of second-order statistics and use a standard
wide-sense-stationary (WSS) approximation so that frequency
components can be analyzed approximately independently.

\subsection{Setup and standing assumptions}

Let $x\in\mathbb{R}^{N}$ with discrete Fourier transform
(DFT) $X(f)$.
Define the power spectral density (PSD)
\begin{equation}\label{eq:psd}
S_X(f)\ :=\ \mathbb{E}\,|X(f)|^2 .
\end{equation}
Parseval's identity gives, for any $u\leftrightarrow U$,
\begin{equation}\label{eq:parseval}
\|u\|_2^2=\frac{1}{N}\sum_{f}|U(f)|^2 .
\end{equation}

Under WSS, the DFT approximately diagonalizes second-order
moments, so each $f$ can be treated separately in
expectation. We use expectations $\mathbb{E}[\cdot]$ over
the data distribution and Gaussian noise. All constants that
do not depend on $f$ are omitted when discussing
relative frequency weighting; our focus is on how
the weighting varies as a function of $S_X(f)$.

\subsection{KL-VAE reconstruction tends to favor low frequencies}

Consider a Gaussian decoder
$p_\theta(x|z)=\mathcal{N}(\mu_\theta(z),\sigma^2 I)$.
Its reconstruction contribution to the ELBO is, up to an
additive constant,
\begin{equation}\label{eq:vae-l2}
-\log p_\theta(x|z)=\frac{1}{2\sigma^2}\,\|x-\mu_\theta(z)\|_2^2 ,
\end{equation}
where we write $\hat x:=\mu_\theta(z)$.
By \eqref{eq:parseval},
\begin{equation}\label{eq:vae-parseval}
\|x-\hat x\|_2^2
=\frac{1}{N}\sum_f |X(f)-\hat X(f)|^2
=\frac{1}{N}\sum_f |E(f)|^2 ,
\end{equation}
where $E(f):=X(f)-\hat X(f)$.

Near the data manifold, the decoder can be locally
approximated by a linear time-invariant (LTI) operator with
frequency response $H(f)$. This approximation provides a
tractable frequency-domain description of local second-order
behavior.
For diffusion, we use a comparable second-order linear
approximation at the denoising step level, so that the
comparison with KL-VAE is carried out under a common
mechanism-level framework.
Accordingly, our analysis is concerned with differences in
objective-level frequency response, rather than biases at the
decoder-architecture level.

\begin{equation}\label{eq:lti}
\hat X(f)\approx H(f)\,X(f)
\Rightarrow
E(f)\approx (1-H(f))\,X(f),
\end{equation}
Taking the expectation over data and using \eqref{eq:psd},
\begin{equation}\label{eq:vae-err}
\mathbb{E}|E(f)|^2
=\mathbb{E}\!\big[|1-H(f)|^2\,|X(f)|^2\big]
\approx |1-H(f)|^2\,S_X(f)\,.
\end{equation}

For relative frequency-weighting analysis, we treat the
residual transfer term $|1-H(f)|^2$ as slowly varying across
$f$ in a first-order approximation, since it typically varies much less across $f$ than the natural-image spectrum $S_X(f)\propto \|f\|^{-\alpha}$. Under this approximation,
\begin{equation}\label{eq:vae-weight}
\mathcal{L}_{\text{VAE}}(f)\ \propto\ S_X(f)\,.
\end{equation}
Equation~\eqref{eq:vae-weight} should be read as an
objective-level tendency: in an $\ell_2$-dominated
reconstruction loss, frequencies with larger spectral energy
contribute more strongly to the objective and its gradients.
Since $S_X(f)$ is overwhelmingly concentrated at low
frequencies in natural images, this objective-level weighting
helps explain the empirical tendency of standard KL-VAEs to
be dominated by low-frequency components.

\subsection{Effect of GAN and LPIPS losses in KL-VAEs}
\label{sec:gan-lpips}

The analysis in \eqref{eq:vae-weight} is based on the pure
Gaussian reconstruction term in the ELBO.
In practice, KL-VAEs are almost always trained with
additional adversarial and perceptual losses, which reshape
the effective objective and, importantly, are not strictly
faithful to the ground-truth image $x_0$. A typical KL-VAE training loss can be written schematically
as
\begin{equation}\label{eq:aug-vaeloss}
\begin{aligned}
\mathcal{L}_{\text{KL-VAE}}
&=\mathcal{L}_{\text{rec}}^{\ell_2}
+\lambda_{\text{perc}}\mathcal{L}_{\text{LPIPS}}\\
&\quad
+\lambda_{\text{adv}}\mathcal{L}_{\text{GAN}}
+\mathrm{KL}(q(z|x)\,\|\,p(z)).
\end{aligned}
\end{equation}
Here $\mathcal{L}_{\text{rec}}^{\ell_2}$ is the Gaussian
reconstruction term, $\mathcal{L}_{\text{LPIPS}}$ is a
feature-space distance between $x$ and $\hat x$, and
$\mathcal{L}_{\text{GAN}}$ is an adversarial loss involving
a discriminator $D$.
The frequency-domain characterization in
\eqref{eq:vae-weight} therefore provides the baseline
bias of the $\ell_2$ term, onto which LPIPS and GAN
contributions are superimposed.

\subsubsection{LPIPS as a feature-space quadratic form.}
Let $\phi(x)$ denote the deep feature extractor used in
LPIPS and consider a first-order expansion around $x_0$:
for small perturbations $\delta x=\hat x-x_0$,
\begin{equation}\label{eq:lpips-linear}
\phi(\hat x)-\phi(x_0)
\ \approx\ J_\phi(x_0)\,\delta x,
\end{equation}
where $J_\phi(x_0)$ is the Jacobian of $\phi$ at $x_0$.
Ignoring channel-wise normalization for simplicity, the
LPIPS term can be approximated as
\begin{equation}\label{eq:lpips-quad}
\mathcal{L}_{\text{LPIPS}}
\ \approx\ \|\,J_\phi(x_0)\,\delta x\,\|_2^2
= \delta x^\top
\big(J_\phi(x_0)^\top J_\phi(x_0)\big)\,\delta x.
\end{equation}
In the Fourier domain, $J_\phi(x_0)^\top J_\phi(x_0)$ acts
as a data- and architecture-dependent filter bank:
some bands receive larger penalties, whereas other bands may
be largely ignored if they do not significantly affect deep
features.
Crucially, LPIPS only penalizes discrepancies that are
visible to $\phi$; two images may have nearly identical
$\phi(\cdot)$ but differ in precise high-frequency layout
(e.g., character strokes or regular facades).

In the simplified model, the LPIPS term induces an
additional frequency weighting
\begin{equation}\label{eq:lpips-weight}
\mathcal{L}_{\text{LPIPS}}(f)
\ \propto\ \tilde w_\phi(f)\,S_{\delta X}(f),
\end{equation}
where $S_{\delta X}(f)$ is the PSD of the reconstruction
error and $\tilde w_\phi(f)$ summarizes the squared gain of
$J_\phi(x_0)$ at frequency $f$.
This weighting is generally not aligned with the
simple $S_X(f)$ structure in \eqref{eq:vae-weight}, and,
because $\phi$ discards exact phase and fine alignment,
minimizing \eqref{eq:lpips-quad} can favor perceptually
plausible textures over pixel-wise fidelity to $x_0$.
Empirically, this manifests as sharp but sometimes
inconsistent details in structured regions.

\subsubsection{GAN loss as a distribution-level constraint.}
The adversarial term further changes the nature of the
objective.
Let $D$ be a discriminator trained to distinguish real images
$x\sim p_{\text{data}}$ from reconstructions $\hat x$.
A standard generator loss is
\begin{equation}\label{eq:gan-loss}
\mathcal{L}_{\text{GAN}}
=\mathbb{E}_{x\sim p_{\text{data}}}
\big[\ell_{\text{adv}}\big(D(\hat x(x))\big)\big],
\end{equation}
where $\hat x(x)$ is the reconstruction of $x$ and
$\ell_{\text{adv}}$ is a classification loss.
The optimal generator under \eqref{eq:gan-loss} is only
required to make the distribution of reconstructions
indistinguishable from $p_{\text{data}}$; there is no
requirement that $\hat x(x)$ equals the specific $x_0$ that
produced the latent $z$.
In other words, GAN training encourages reconstructions to
lie on a realistic image manifold, but it is indifferent among
different points on that manifold that share the same
discriminator score.

Linearizing $D$ around a reconstruction $\hat x$ gives a
gradient of the form
\begin{equation}\label{eq:gan-grad}
\nabla_{\hat x}\mathcal{L}_{\text{GAN}}
\ \approx\ J_D(\hat x)^\top \nabla \ell_{\text{adv}}(D(\hat x)),
\end{equation}
which depends on the local decision boundary of $D$ rather
than on $x_0$.
Since $D$ is typically a deep convolutional network, the
direction \eqref{eq:gan-grad} reflects features that most
reduce the discriminator's confidence, and can introduce
high-frequency content that makes $\hat x$ look
more ``typical'' without necessarily moving it closer to the
specific target $x_0$ in pixel space.
From the standpoint of per-sample fidelity, the GAN term
therefore acts as a distribution-level prior rather
than a pointwise reconstruction penalty.

\subsubsection{Combined effect.}
The augmented KL-VAE
objective \eqref{eq:aug-vaeloss} balances three tendencies:
(i) the $\ell_2$ term, which linearly emphasizes
high-energy low-frequency components as in
\eqref{eq:vae-weight}; (ii) the LPIPS term, which reweights
frequencies according to deep features and is tolerant to
certain structured high-frequency mismatches; and (iii) the
GAN term, which pushes reconstructions toward a realistic,
distribution-level manifold rather than toward the exact
input $x_0$.
This combination improves perceptual quality but relaxes
per-sample fidelity constraints, especially on mid–high
frequencies that matter for structured details---consistent
with the empirical behavior observed in Fig.~2(a) and the
analysis in Sec.~3 of the main paper.

\subsection{Diffusion induces a concave and more frequency-balanced spectral weighting}

We next analyze a canonical diffusion-style objective in the
frequency domain.
For concreteness, we work with a DDPM-like forward
process and $x_0$-prediction ELBO reweighting; rectified
flow and other parameterizations can be mapped to the same
framework via different per-step weights
(see Sec.~\ref{sec:alt-param}).
Consider the DDPM forward process:
\begin{equation}\label{eq:forward}
x_t=\sqrt{\bar\alpha_t}\,x_0+\sqrt{1-\bar\alpha_t}\,\varepsilon,
\qquad \varepsilon\sim\mathcal{N}(0,I),
\end{equation}
which holds elementwise in frequency:
\begin{equation}\label{eq:forward-f}
X_t(f)=\sqrt{\bar\alpha_t}\,X(f)
+\sqrt{1-\bar\alpha_t}\,\varepsilon(f).
\end{equation}
Define the stepwise signal-to-noise ratio (SNR)
\begin{equation}\label{eq:snr}
\mathrm{SNR}(t)=\frac{\bar\alpha_t}{1-\bar\alpha_t}\,.
\end{equation}

At fixed $(t,f)$, restrict attention to linear estimators of the
form $\hat X=g_t(f)\,X_t$ and minimize
$\mathbb{E}|X-\hat X|^2$.
The Wiener--Hopf solution is
\begin{equation}\label{eq:wiener-g}
g_t^*(f)=\frac{\operatorname{Cov}(X,X_t)}{\operatorname{Var}(X_t)} .
\end{equation}
Using \eqref{eq:forward-f}, $X\perp \varepsilon$, and
$\mathbb{E}|\varepsilon|^2=1$,
\begin{equation}
\label{eq:second-order}
\begin{aligned}
\operatorname{Cov}(X,X_t) &= \sqrt{\bar\alpha_t}\,S_X(f),\\
\operatorname{Var}(X_t)   &= \bar\alpha_t\,S_X(f) + (1-\bar\alpha_t),\\
\operatorname{Var}(X)     &= S_X(f).
\end{aligned}
\end{equation}
The minimum mean-squared error of this LMMSE estimator is
\begin{align}
\mathrm{MSE}_t^*(f)
&= \operatorname{Var}(X)
   - \frac{\operatorname{Cov}(X,X_t)^2}{\operatorname{Var}(X_t)} \nonumber \\
&= \frac{S_X(f)}{1+\mathrm{SNR}(t)\,S_X(f)}.
\label{eq:mse-per-step}
\end{align}
This is the optimal linear reconstruction error for
frequency $f$ at step $t$ under the WSS approximation. A
finite-capacity nonlinear decoder will only approximate this
behavior, so \eqref{eq:mse-per-step} should be viewed as a
second-order mechanistic proxy rather than an exact model
of the learned denoiser.

We briefly recall that the diffusion training objective can be
derived from a variational lower bound.
Let $q(x_{1:T}\mid x_0)$ denote the forward noising process
and $p_\theta(x_{0:T})$ the learned reverse process.
The ELBO can be written as

{\small
\begin{equation}
\begin{aligned}
\log p(x_0)
&\geq \mathbb{E}_{q(x_{1:T}|x_0)}
\Bigg[\log \frac{p_\theta(x_{0:T})}{q(x_{1:T}|x_0)}\Bigg] \\
&= \mathbb{E}_{q(x_1|x_0)} [\log p_\theta(x_0|x_1)] \\
&- D_{\mathrm{KL}}(q(x_T|x_0)\|p(x_T)) \\
&- \sum_{t=2}^{T}
\mathbb{E}_{q(x_t|x_0)}
\big[D_{\mathrm{KL}}(q(x_{t-1}|x_t,x_0)\|p_\theta(x_{t-1}|x_t))\big].
\end{aligned}
\label{eq:diffusion_elbo}
\end{equation}
}

Here, the first term corresponds to reconstruction
consistency, the second to prior matching, and the last sum
to multi-step denoising consistency.
A convenient way to see where the SNR weights in
\eqref{eq:snr-weights} come from is to start from the ELBO
of the variational diffusion model with an $x_0$-prediction
parameterization.
For each discrete diffusion step $t$, the ELBO contains a
KL term between the true reverse transition
$q(x_{t-1}\mid x_t,x_0)$ and the model transition
$p_\theta(x_{t-1}\mid x_t)$.
Under the standard Gaussian parameterization of the
forward process, the posterior $q(x_{t-1}\mid x_t,x_0)$ is
Gaussian with mean $\mu_q(x_t,x_0)$ and variance
\begin{equation}
\sigma_q^2(t)
=\frac{(1-\alpha_t)(1-\bar\alpha_{t-1})}{1-\bar\alpha_t}\,.
\end{equation}
If we parameterize the model by predicting $\hat x_0(x_t)$
and set
$p_\theta(x_{t-1}\mid x_t)
=\mathcal{N}(\mu_q(x_t,\hat x_0(x_t)),\sigma_q^2(t)I)$,
the KL term reduces to a weighted squared error between
$\hat x_0(x_t)$ and $x_0$.
Because $\mu_q(x_t,x_0)$ is affine in $x_0$, we can write
\begin{equation}
\mu_q(x_t,x_0)-\mu_q(x_t,\hat x_0)
=c_t\,\bigl(x_0-\hat x_0(x_t)\bigr),
\end{equation}
with
\begin{equation}
c_t
=\frac{\sqrt{\bar\alpha_{t-1}}\,(1-\alpha_t)}{1-\bar\alpha_t}\,.
\end{equation}
Thus the ELBO contribution at step $t$ is
\begin{equation}
\begin{aligned}
\mathcal{L}_t^{\text{ELBO}}
&=\frac{1}{2\sigma_q^2(t)}\,
\mathbb{E}\bigl\|
\mu_q(x_t,x_0)-\mu_q(x_t,\hat x_0(x_t))
\bigr\|_2^2 \\
&=\frac{c_t^2}{2\sigma_q^2(t)}\,
\mathbb{E}\bigl[\|\hat x_0(x_t)-x_0\|_2^2\bigr].
\end{aligned}
\end{equation}
Substituting the expressions for $c_t$ and $\sigma_q^2(t)$
and simplifying yields
\begin{equation}
\frac{c_t^2}{2\sigma_q^2(t)}
= \frac{1}{2}\,
\frac{\bar\alpha_{t-1}(1-\alpha_t)}
{(1-\bar\alpha_{t-1})(1-\bar\alpha_t)} .
\end{equation}
Using $\bar\alpha_t=\bar\alpha_{t-1}\alpha_t$, this factor can
be rewritten as
\begin{equation}
\begin{aligned}
\frac{\bar\alpha_{t-1}(1-\alpha_t)}
{(1-\bar\alpha_{t-1})(1-\bar\alpha_t)}
&= \frac{\bar\alpha_{t-1}-\bar\alpha_t}
{(1-\bar\alpha_{t-1})(1-\bar\alpha_t)}\\
&= \frac{\bar\alpha_{t-1}}{1-\bar\alpha_{t-1}}
-\frac{\bar\alpha_t}{1-\bar\alpha_t}.
\end{aligned}
\end{equation}
Defining the per-step signal-to-noise ratio
\eqref{eq:snr}, we obtain the exact $x_0$-prediction
reweighted loss
\begin{equation}\label{eq:snr-weights}
\mathcal{L}_t
=\tfrac{1}{2}\bigl(\mathrm{SNR}(t{-}1)-\mathrm{SNR}(t)\bigr)
\cdot \mathbb{E}\bigl[\|\hat x_0(x_t)-x_0\|_2^2\bigr].
\end{equation}
In other words, each diffusion step carries a weight equal
to the drop in SNR between steps $t{-}1$ and $t$.

\subsubsection{Aggregating along the SNR axis.}
Summing \eqref{eq:snr-weights} over $t$ forms a
Riemann sum along the monotone SNR axis.
If we plug the LMMSE proxy \eqref{eq:mse-per-step}
for the per-frequency error into \eqref{eq:snr-weights},
aggregation over $t$ yields the effective diffusion
loss at frequency $f$:
\begin{align}\label{eq:snr-integral}
\mathcal{L}_{\text{diff}}(f)
&\propto \sum_t
\tfrac{1}{2}\bigl(\mathrm{SNR}(t{-}1)-\mathrm{SNR}(t)\bigr)\,
\mathrm{MSE}_t^*(f) \nonumber\\
&\xrightarrow[\text{cont.}]{}\;
\int_{\mathrm{SNR}_{\min}}^{\mathrm{SNR}_{\max}}\!
\frac{S_X(f)}{\,1+\mathrm{SNR}\cdot S_X(f)\,}\,\mathrm d\mathrm{SNR}\,.
\end{align}
In this view, the diffusion objective integrates per-step
errors along the SNR axis with step size
$\Delta\mathrm{SNR}(t)\approx \mathrm{SNR}(t{-}1)-\mathrm{SNR}(t)$.
With the substitution $u=1+\mathrm{SNR}\cdot S_X(f)$, we
obtain
\begin{equation}\label{eq:log-ratio}
\mathcal{L}_{\text{diff}}(f)\ \propto\
\log\!\Big(\frac{1+\mathrm{SNR}_{\max}S_X(f)}
{1+\mathrm{SNR}_{\min}S_X(f)}\Big)\,.
\end{equation}
When $\mathrm{SNR}_{\min}\approx 0$, this simplifies to
\begin{equation}\label{eq:log-approx}
\mathcal{L}_{\text{diff}}(f)
\ \approx\ \log\!\big(1+c\,S_X(f)\big),
\qquad c\simeq \mathrm{SNR}_{\max}\,.
\end{equation}
Thus, in this simplified model, diffusion yields an
increasing yet concave dependence on $S_X(f)$: large
low-frequency spectral mass is progressively saturated,
whereas lower-energy mid/high-frequency components remain
comparatively more distinguishable.

\subsubsection{Asymptotics and sensitivity.}
From \eqref{eq:log-ratio}, the derivative of the
frequency-dependent term with respect to spectral energy is

\begin{equation}\label{eq:grad}
\begin{aligned}
\frac{\partial \mathcal{L}_{\text{diff}}(f)}{\partial S_X(f)}
&=
\frac{\mathrm{SNR}_{\max}}{1+\mathrm{SNR}_{\max}S_X(f)} \\
&-
\frac{\mathrm{SNR}_{\min}}{1+\mathrm{SNR}_{\min}S_X(f)}.
\end{aligned}
\end{equation}

When $\mathrm{SNR}_{\min}\approx 0$, this further reduces to
\begin{equation}
\frac{\partial \mathcal{L}_{\text{diff}}(f)}{\partial S_X(f)}
\approx
\frac{c}{1+c\,S_X(f)}.
\end{equation}
Hence the marginal sensitivity decreases as $S_X(f)$ grows:
(i) low frequencies with very large spectral mass
($S_X(f)\gg 1/c$) saturate in their marginal effect; (ii) high
frequencies with tiny spectral mass ($S_X(f)\ll 1/c$) are
weighted more uniformly.
This contrasts with the linear dependence in
\eqref{eq:vae-weight}, whose marginal sensitivity is
constant in $S_X(f)$. Therefore, relative to the
linear KL-VAE weighting, diffusion is less dominated by
large low-frequency energy and proportionally more
sensitive to frequencies with smaller spectral mass.

In the low- and high-frequency limits under
\eqref{eq:log-approx},
\begin{align}
\mathcal{L}_{\text{diff}}(f)
&=\log\big(c\,S_X(f)\big)+o(1),
\quad S_X(f)\to\infty, \label{eq:lowf}\\
\mathcal{L}_{\text{diff}}(f)
&=c\,S_X(f)+O\big(S_X(f)^2\big),
\quad S_X(f)\to 0. \label{eq:highf}
\end{align}
Thus diffusion behaves almost linearly on tiny
spectral mass and approximately logarithmically on large
spectral mass, whereas the KL-VAE reconstruction term
remains linear throughout.

\subsection{Concise comparison and properties}

From \eqref{eq:vae-weight} and \eqref{eq:log-ratio},
{\small
\begin{equation}
\mathcal{L}_{\text{VAE}}(f)\propto S_X(f)
\text{vs.}
\mathcal{L}_{\text{diff}}(f)\propto
\log\!\Big(\frac{1+\mathrm{SNR}_{\max}S_X(f)}
{1+\mathrm{SNR}_{\min}S_X(f)}\Big).
\end{equation}
}
The diffusion weighting is increasing and strictly concave
in $S_X(f)$, while the KL-VAE reconstruction weighting is
linear.
Concavity is precisely what yields saturation on
large-energy low frequencies and relatively stronger
sensitivity to lower-energy mid/high frequencies in this
model.

\subsection{Alternative parameterizations and schedules}
\label{sec:alt-param}

\subsubsection{$\epsilon$-, $v$-, and rectified-flow parameterizations.}
Equation~\eqref{eq:mse-per-step} stems from the LMMSE
estimator of $x_0$ from $x_t$ and is independent of how
the model parameterizes its prediction.
What changes between $x_0$-, $\epsilon$-, $v$-, and
rectified-flow-style predictors is the time weighting
replacing \eqref{eq:snr-weights}.
Let $w_t\ge 0$ denote the per-step training weight induced by
a given parameterization and schedule. Then, in full
generality,
\begin{equation}\label{eq:generic-agg}
\mathcal{L}_{\text{diff}}(f)\ \propto\
\sum_t w_t\,
\frac{S_X(f)}{\,1+\mathrm{SNR}(t)\,S_X(f)\,}\,.
\end{equation}
Our DIFF-AE implementation uses a rectified-flow-style
parameterization, which corresponds to a particular choice
of $w_t$ and an implicit monotone mapping between $t$
and an effective SNR.
This changes the exact numerical weighting but preserves
the key qualitative feature: for nonnegative weights, the
dependence on $S_X(f)$ remains increasing and concave,
hence more frequency-balanced than the linear baseline.

If $w_t$ is constant, the resulting weighting approximates
a Riemann sum with a different measure on the SNR axis
(e.g., uniform in $t$ or uniform in $\log\mathrm{SNR}$).
This again affects the exact scaling, not the basic concavity
with respect to $S_X(f)$.

\subsubsection{Schedules.}
Discrete $\{\bar\alpha_t\}$ induce a discrete set of
$\mathrm{SNR}(t)$.
When $\mathrm{SNR}(t)$ is monotone, \eqref{eq:snr-integral}
is the continuous limit with step size
$\Delta\mathrm{SNR}(t)\approx\mathrm{SNR}(t{-}1)-\mathrm{SNR}(t)$.
If $t$ is uniform in $\log\mathrm{SNR}$, the integral becomes

{\small
\begin{equation}
\int \frac{S_X(f)}{1+\mathrm{SNR}\,S_X(f)}\,\mathrm d\log\mathrm{SNR}
= \int \frac{S_X(f)}{1+\mathrm{SNR}\,S_X(f)}\,
\frac{\mathrm d\mathrm{SNR}}{\mathrm{SNR}}.
\end{equation}
}

which is a different yet still concave weighting in $S_X(f)$.

\subsection{Assumptions, scope, and practical checklist}

\subsubsection{Assumptions.}
\begin{enumerate}
\item \emph{Local linearization:}
we use \eqref{eq:lti} as a first-order approximation to the
KL-VAE decoder near the data manifold.
\item \emph{WSS:} the DFT approximately diagonalizes the
covariance, making \eqref{eq:psd} meaningful per
frequency.
\item \emph{Gaussian forward noise:}
\eqref{eq:forward} specifies the diffusion-style process.
\item \emph{LMMSE/Wiener proxy:} \eqref{eq:mse-per-step}
is used as a mechanism-level approximation for
non-Gaussian data and finite-capacity networks.
\item \emph{Monotone SNR schedule:} this allows the
discrete sum to pass to \eqref{eq:snr-integral}.
\item For the compact form \eqref{eq:log-approx},
assume $\mathrm{SNR}_{\min}\approx 0$; otherwise use the
more general form \eqref{eq:log-ratio}.
\item Rectified-flow and other parameterizations are
modeled via effective nonnegative weights $w_t$ in
\eqref{eq:generic-agg}; our claims concern the
shape in $S_X(f)$ rather than exact constants.
\item \emph{Objective-level comparison:} the analysis
isolates the spectral weighting induced by the training
objectives themselves and does not explicitly model the
architecture- or optimization-level low-frequency bias of
neural networks, which is treated as a shared additional
effect across methods.
\end{enumerate}

\subsubsection{Takeaway.}
Within this objective-level frequency-domain model, KL-VAEs
lead to an approximately linear weighting in $S_X(f)$
(low-frequency dominance), whereas diffusion-style
objectives induce an increasing, concave, roughly
logarithmic weighting in $S_X(f)$ (\textbf{saturating within high-energy low-frequency components while preserving sensitivity in low-energy mid–high-frequency ones}).
We do not claim this captures every detail of practical
training, but it provides an explanation that is
qualitatively consistent with the empirical observation that
diffusion decoders preserve fine details better and close the
mid–high-frequency gap typical for KL-VAE tokenizers.

\section{Experimental Details}
\label{app:exp_details}

This section provides additional information on the experimental setup, distillation procedure (if any), and the design of our user study.

\subsection{Experimental Setup}
\label{app:exp_setup}

For the encoder, we adopt the VQGAN~\cite{vqgan} encoder backbone in DIFF-AE. For the decoder, we use a U-Net architecture following~\cite{vallaeys2025ssdd}. The latent produced by the encoder is upsampled via nearest-neighbor interpolation and concatenated channel-wise with $x_t$. Empirically, we set $\lambda_1=1$ and $\lambda_2=0.8$, where $\lambda_3$ follows the setting in~\cite{yao2025reconstruction}. Unless otherwise specified, the number of sampling steps is set to 8, and the latent representation is configured with a 16× spatial downsampling factor and 32 channels (f16c32). Dinov3~\cite{simeoni2025dinov3} is used as the vision foundation model in our t-VF loss. For the downstream generative model, we use LightningDiT. All training is conducted on the ImageNet~\cite{imgnet} training split. We follow the ADM~\cite{dhariwal2021diffusion} preprocessing protocol: center-crop and resize images to $256\times256$. We pre-extract all latents from the tokenizer and train LightningDiT at $256$ resolution. The patch size is set to $1$ so that the overall system downsampling rate is $16$. This follows VA-VAE~\cite{yao2025reconstruction}, all compression is handled by the tokenizers. Unless otherwise specified, the remaining architectural hyperparameters follow DiT~\cite{peebles2023scalable}. For optimization, we use AdamW~\cite{adamw} with a constant learning rate of $1\times10^{-4}$ and a global batch size of $256$. We apply gradient clipping and an exponential moving average (EMA) to the generative model for stable training. All experiments are run on NVIDIA A800 GPUs.

\subsubsection{Sampling strategy.}
The sampling schedule follows the timestep selection strategy of
~\cite{vallaeys2025ssdd}.
Prior work~\cite{zhao2024eps_vae} reports that reconstruction quality is
non-monotonic in the number of sampling steps $N$: single-step decoding
tends to optimize low-level distortion metrics (e.g., PSNR), whereas
perceptual metrics (LPIPS, rFID) improve up to an intermediate number
of steps before degrading, reflecting the perception–distortion
trade-off.
In all DIFF-AE experiments, the diffusion decoder is run for $N=8$
denoising steps using the scheduler of ~\cite{sargent2025flow},
with timesteps
\begin{equation}
t_i \;=\; \Big(\tfrac{N-i+1}{N}\Big)^{\rho}, \qquad
i \in \{1,\dots,N\},\ \rho = 2.
\end{equation}
This configuration corresponds to a reasonable operating point on the
perception–distortion curve and is not tuned specifically to DIFF-AE.

\subsubsection{U-Net.}
The diffusion decoder is instantiated as a U-Net with latent
transformer, following the U-ViT-style design of ~\cite{vallaeys2025ssdd, hoogeboom2023simple}.
The backbone consists of four resolution levels with two convolutional
ResNet blocks per level and three convolutional downsampling and
upsampling stages.
Attention layers in the standard U-Net are removed, and a single
transformer block is inserted at the bottleneck, operating on tokens
formed from $8{\times}8$ pixel patches.
Each transformer block uses the GEGLU activation
function~\cite{swiglu}, a $4{\times}$ expansion of the hidden
dimension in the MLP, and standard multi-head self-attention following ~\cite{vaswani2017attention}.
Architectural hyperparameters are kept consistent with these prior
works~\cite{vallaeys2025ssdd, hoogeboom2023simple}.

\begin{figure*}[t]
    \centering
    \begin{subfigure}[b]{0.23\linewidth}
        \centering
        \includegraphics[width=\linewidth]{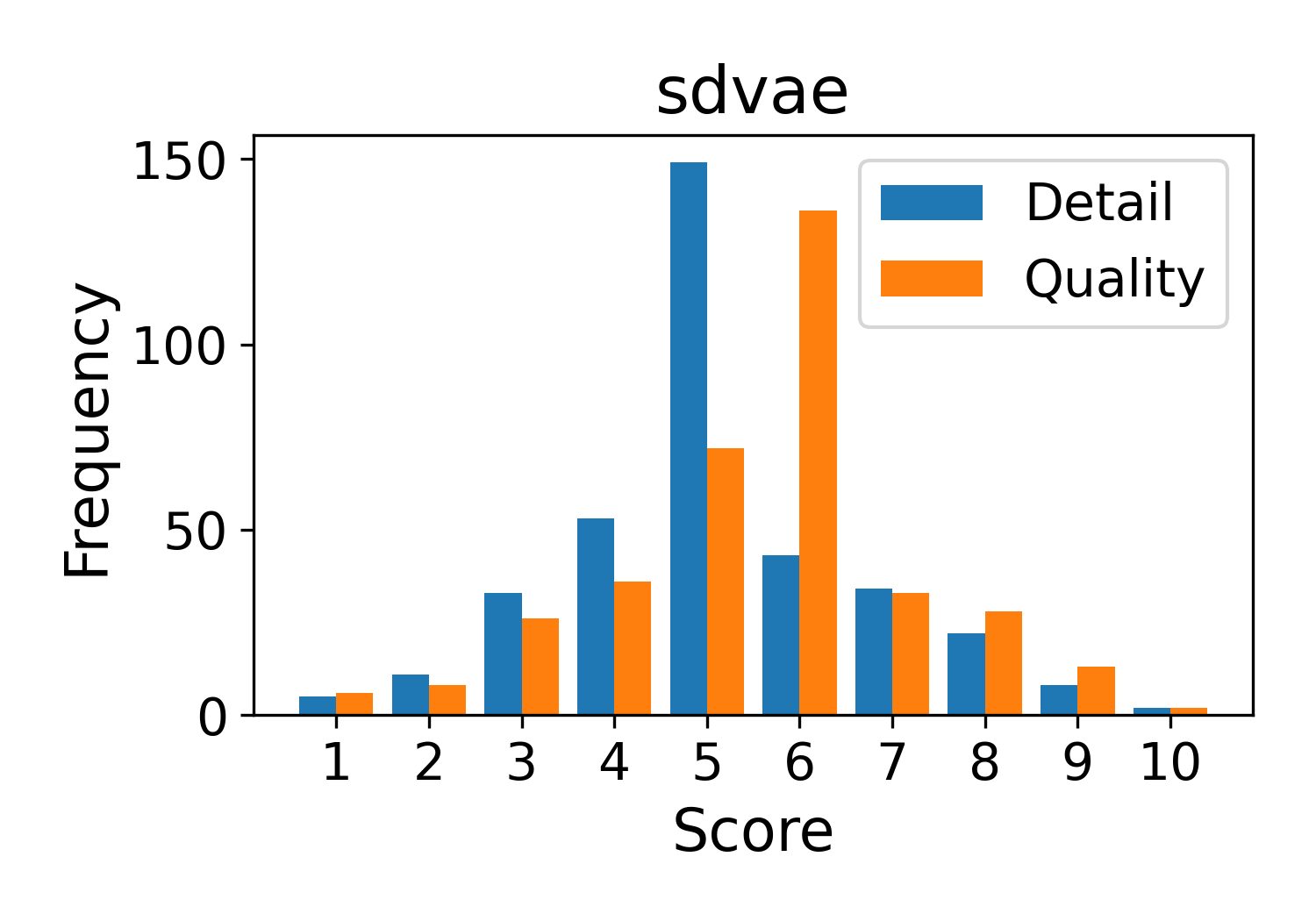}
        \caption{SD-VAE}
    \end{subfigure}
    \begin{subfigure}[b]{0.23\linewidth}
        \centering
        \includegraphics[width=\linewidth]{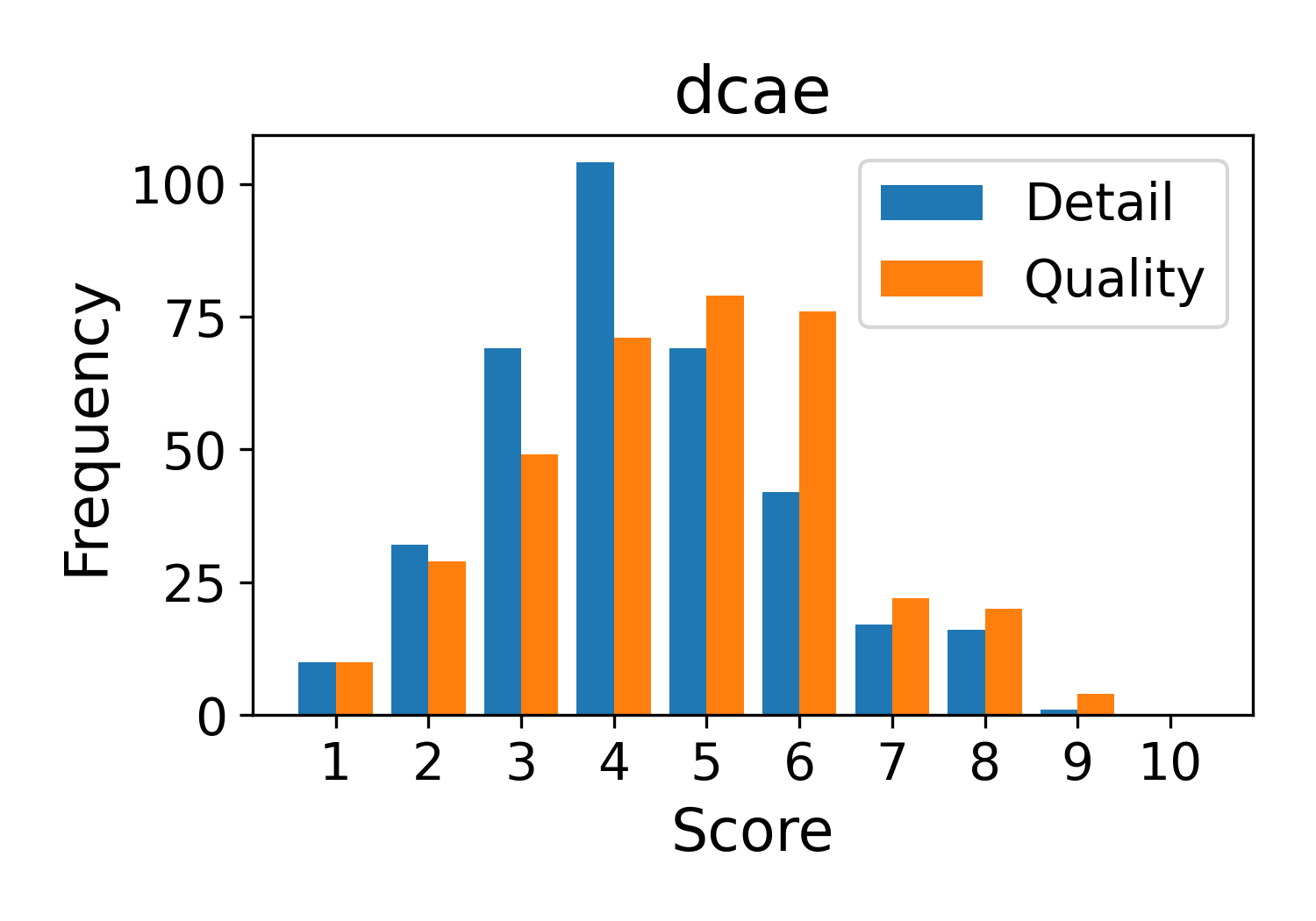}
        \caption{DC-AE}
    \end{subfigure}
    \begin{subfigure}[b]{0.23\linewidth}
        \centering
        \includegraphics[width=\linewidth]{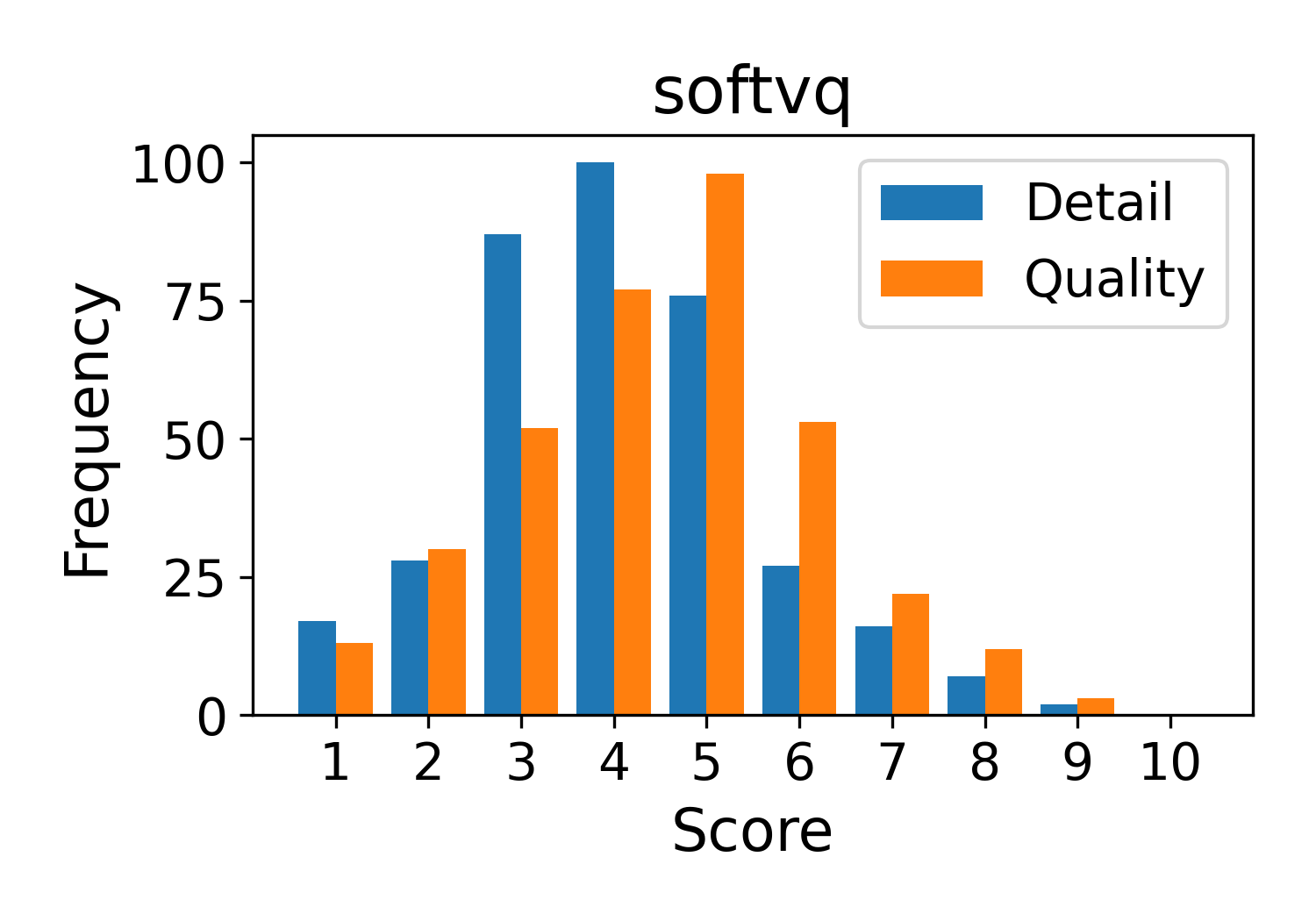}
        \caption{SoftVQ}
    \end{subfigure}
    \begin{subfigure}[b]{0.23\linewidth}
        \centering
        \includegraphics[width=\linewidth]{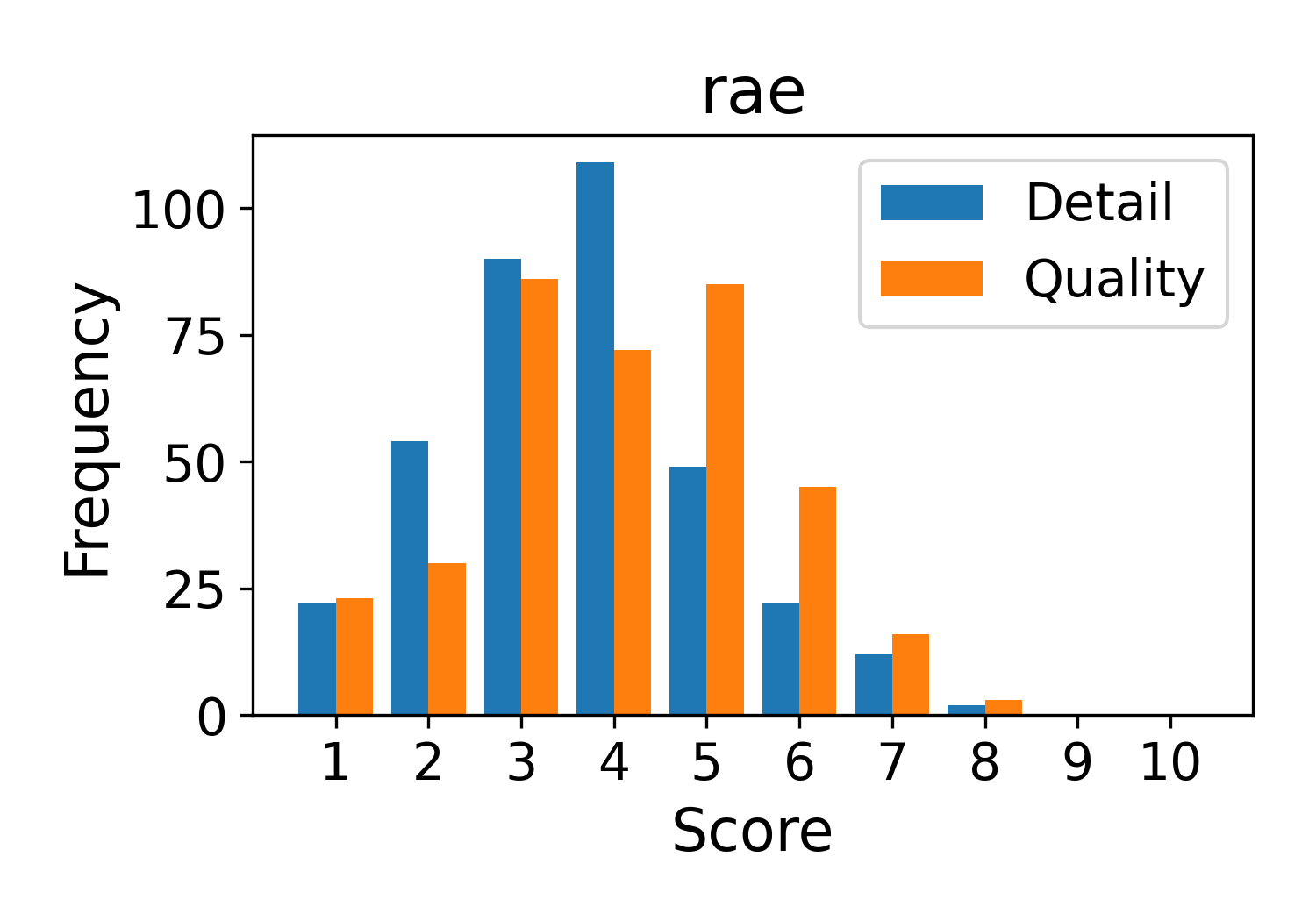}
        \caption{RAE}
    \end{subfigure}

    \vspace{0.5em}

    \hspace{0.12\linewidth} %
    \begin{subfigure}[b]{0.23\linewidth}
        \centering
        \includegraphics[width=\linewidth]{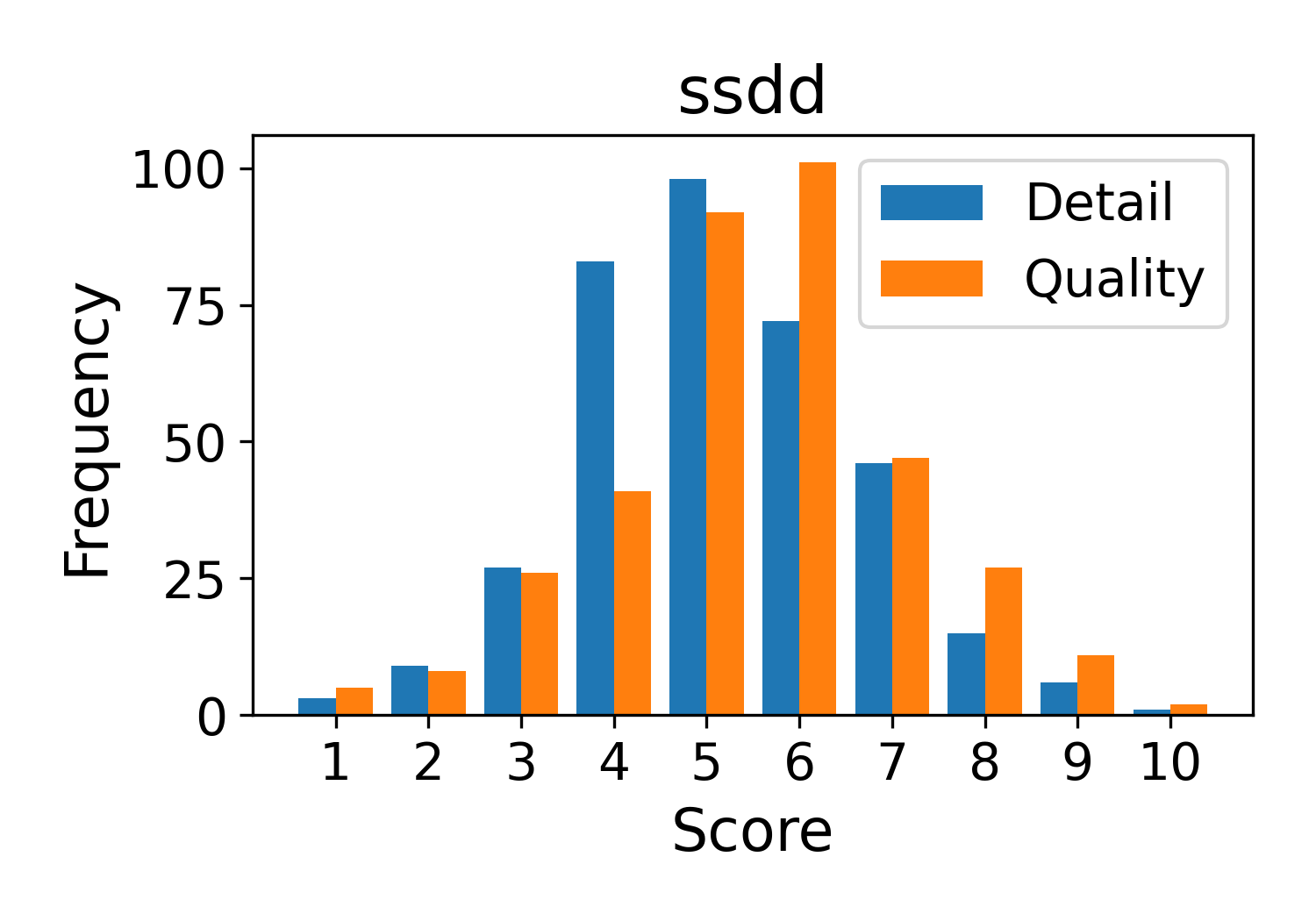}
        \caption{SSDD}
    \end{subfigure}
    \begin{subfigure}[b]{0.23\linewidth}
        \centering
        \includegraphics[width=\linewidth]{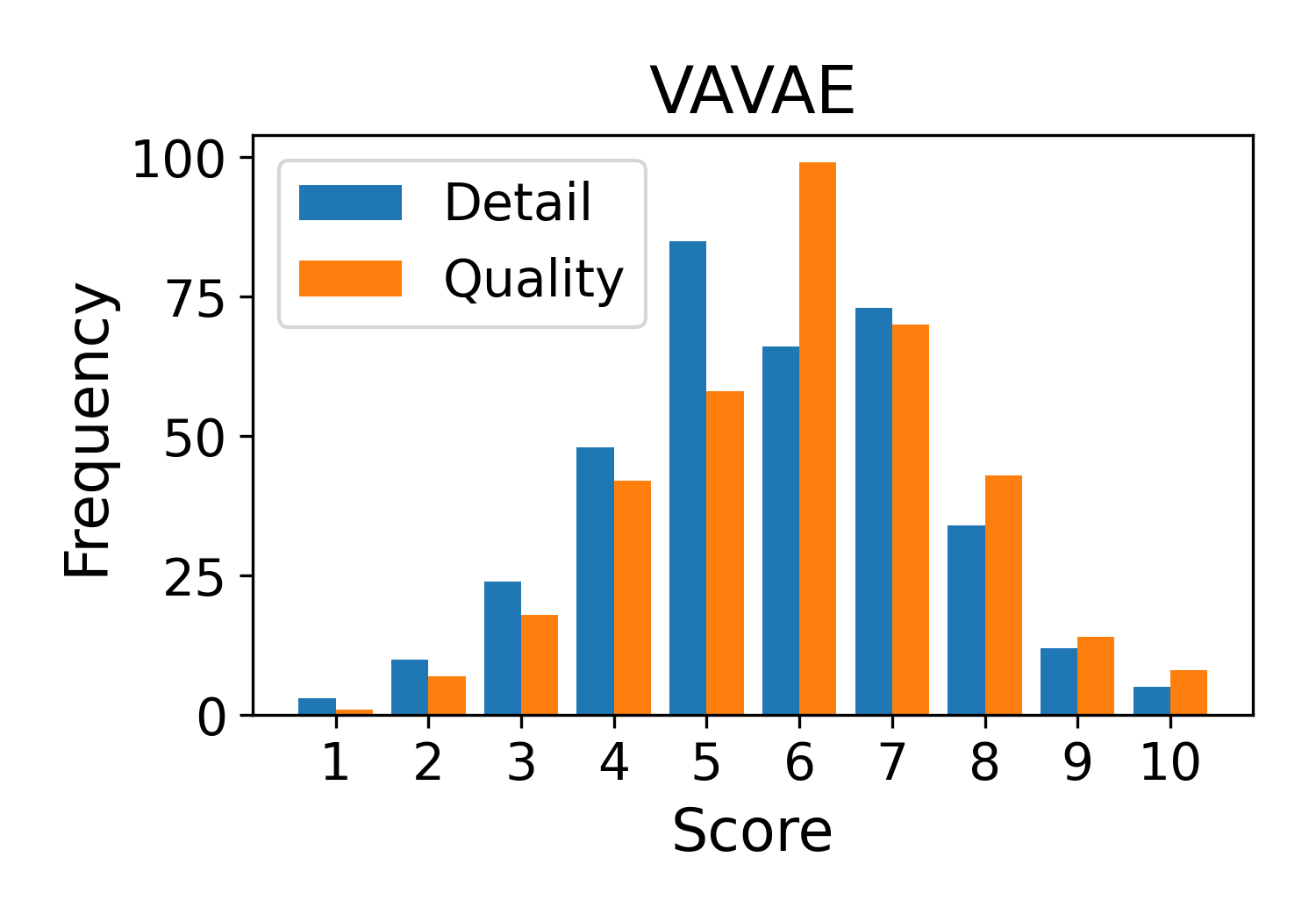}
        \caption{VAVAE}
    \end{subfigure}
    \begin{subfigure}[b]{0.23\linewidth}
        \centering
        \includegraphics[width=\linewidth]{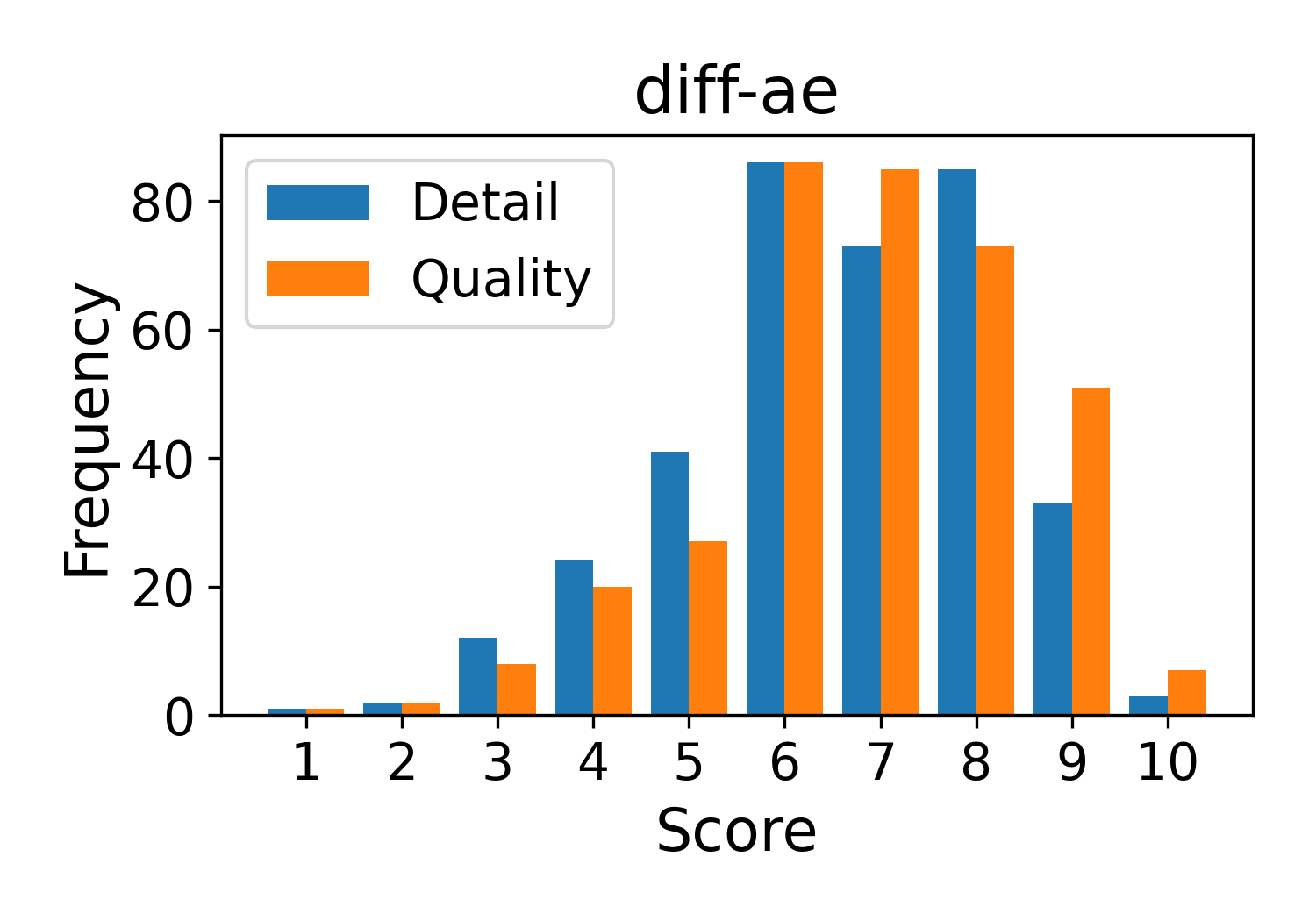}
        \caption{DIFF-AE}
    \end{subfigure}

    \caption{\textbf{Histograms of human evaluation results for different tokenizers.}
    Each panel corresponds to one tokenizer, where the horizontal axis denotes the rating score and the vertical axis denotes the frequency.
    DEC measures the detail consistency between the reconstructed and
    ground-truth images, and OVQ denotes the overall visual quality. Both DEC and
    OVQ are scored on a discrete scale (1–10).
    }
    \label{fig:seven_models}
\end{figure*}

\subsection{Distillation Details}
\label{app:distillation_details}

To address the sampling cost of multi-step diffusion decoders, we distill their behavior into a single-step decoder, following ~\cite{vallaeys2025ssdd}. Concretely, we freeze a trained multi-step decoder $D_{\text{ref}}$ as a teacher and use it to produce reference reconstructions $\hat{x}_{\text{ref}}$. For each training image $x$, we encode $z = E(x)$, sample $\varepsilon \sim \mathcal{N}(0, I)$, and obtain a teacher reconstruction
\begin{equation}
\hat{x}_{\text{ref}} = D_{\text{ref}}^{(T)}(\varepsilon, z),
\end{equation}
where $D_{\text{ref}}^{(T)}$ denotes the standard $T$-step reverse process. We then fine-tune a student decoder $D$ that operates with a single step ($t{=}1$), reusing the same $(z,\varepsilon)$ and optimizing a distillation objective that mirrors the original training losses. Specifically, we define
\begin{align}
&\mathcal{L}_{\mathrm{FM}}^{\text{distill}}
= \big\|\hat{x}_{\text{ref}} - \varepsilon - D(x_t, 1, z)\big\|_2^2,\\
&\mathcal{L}_{\mathrm{LPIPS}}^{\text{distill}}
= \mathrm{LPIPS}(x, \hat{x}_0),
\end{align}
where $x_t$ is the noised image at $t{=}1$ and $\hat{x}_0$ is the corresponding one-step reconstruction predicted by $D$. In contrast to approaches that distill using only an $\ell_2$ regression loss, we retain the full training objective during distillation by evaluating both the flow-matching and LPIPS terms against teacher outputs. This allows the distilled decoder to closely match the perceptual and generative behavior of the multi-step teacher while running in a single step, yielding substantially higher efficiency with only a minor quality drop.

\subsection{VF loss}
\label{app:vf-loss}

The VF loss consists of two components: a marginal cosine similarity loss and a marginal distance matrix similarity loss. Both are formulated as simple plug-and-play modules that are decoupled from the VAE architecture.

\subsubsection{Marginal Cosine Similarity Loss.}

Given an input image \( I \), the image is fed into both the visual tokenizer encoder and a frozen vision foundation model, producing image latents \( Z \) and foundation features \( F \), respectively. The latent representation \( Z \) is then projected to the feature dimension of \( F \) through a linear mapping \( W \in \mathbb{R}^{d_f \times d_z} \), yielding \( Z' \), as defined in Eq.~\ref{eq:feature_projection}.

\begin{equation}
\label{eq:feature_projection}
Z' = W Z
\end{equation}

The marginal cosine similarity loss, denoted by \(\mathcal{L}_{\text{mcos}}\), is defined in Eq.~\ref{eq:margin_cos} to align the projected latent feature \( z'_{ij} \) with the corresponding foundation feature \( f_{ij} \) at each spatial location \((i,j)\). Specifically, the cosine similarity is computed for each feature pair, a margin \( m_1 \) is introduced, and \(\mathrm{ReLU}\) is applied so that only feature pairs with insufficient alignment contribute to the loss. The loss is averaged over the \(h \times w\) spatial grid.

\begin{equation}
\label{eq:margin_cos}
\mathcal{L}_{\text{mcos}} = \frac{1}{h \times w} \sum_{i=1}^{h} \sum_{j=1}^{w} \mathrm{ReLU} \left( 1 - m_1 - \frac{z'_{ij} \cdot f_{ij}}{\|z'_{ij}\| \|f_{ij}\|} \right)
\end{equation}

\subsubsection{Marginal Distance Matrix Similarity Loss.}

Although \(\mathcal{L}_{\text{mcos}}\) enforces pointwise alignment, it does not explicitly constrain the internal relational structure of the features. To address this limitation, a marginal distance matrix similarity loss is introduced.

As defined in Eq.~\ref{eq:dist_matrix_sim_margin}, \(\mathcal{L}_{\text{mdms}}\) aligns the pairwise similarity structure of feature matrices \( z \) and \( f \). Let \(N = h \times w\) denote the number of elements in each flattened feature map. For each pair \((i,j)\), the absolute difference between the cosine similarities in \( z \) and \( f \) is computed, followed by a margin \( m_2 \). The \(\mathrm{ReLU}\) operation retains only those discrepancies that exceed the margin.

\begin{equation}
\label{eq:dist_matrix_sim_margin}
\mathcal{L}_{\text{mdms}} = \frac{1}{N^2} \sum_{i,j} \mathrm{ReLU} \left( \left| \frac{z_i \cdot z_j}{\|z_i\| \|z_j\|} - \frac{f_i \cdot f_j}{\|f_i\| \|f_j\|} \right| - m_2 \right)
\end{equation}

\par\begingroup
\subsubsection{Adaptive Gradient Balancing.}
We define the unweighted base alignment loss as
$\mathcal{L}_{\text{VF}}=\mathcal{L}_{\text{mcos}}+\mathcal{L}_{\text{mdms}}$.
Following adaptive loss weighting~\cite{vqgan}, we compute gradient norms
with respect to the encoder's last convolutional layer, $\theta_E$,
before backpropagation. For a sampled timestep $t$,
\begin{equation}
\label{eq:adaptive_weighting}
w_{\text{adaptive}}(t)
=\frac{\|\nabla_{\theta_E}\mathcal{L}_{\text{score}}^t\|_2}
       {\|\nabla_{\theta_E}\mathcal{L}_{\text{VF}}\|_2}.
\end{equation}
This factor accounts for the changing flow-matching gradient magnitude
across timesteps. Applying the step-aware schedule gives
\begin{equation}
\label{eq:vf_loss}
\mathcal{L}_{\text{t-VF}}^t
=\beta_t w_{\text{adaptive}}(t)
 \big(\mathcal{L}_{\text{mcos}}+\mathcal{L}_{\text{mdms}}\big).
\end{equation}
Thus, adaptive balancing sets the gradient scale at the sampled timestep,
while $\beta_t$ strengthens relative alignment early and relaxes it late.
The overall scalar strength is controlled by $\lambda_3$ in
Eq.~\ref{eq:final_loss}; the base VF loss itself contains no additional
adaptive or global weight.
\par\endgroup

\subsection{User Study}
\label{app:user_study}

The user study is conducted via a questionnaire administered to participants who did not take part in this research. To effectively compare the performance of different models while balancing efficiency, fairness, and discriminability, we first select 50 samples from the 256×256 ImageNet~\cite{imgnet} validation set that are sensitive to the consistency of high-frequency details, such as images containing buildings, text, symbols, or other structured visual regions. These samples are then mixed with 20 regular images, and eight sets of samples are randomly drawn for use in the questionnaire. Due to limitations in available open-source implementations, we perform inference with SD-VAE~\cite{rombach2022high}, DC-AE~\cite{dcae}, softVQ~\cite{chen2025softvq}, RAE~\cite{zheng2025diffusion}, SSDD (demo)~\cite{vallaeys2025ssdd}, and VAVAE~\cite{yao2025reconstruction} to obtain reconstructed images corresponding to the selected samples, which are then used as stimuli in the questionnaire.

Tab.~\ref{tab:img_recon_eval} presents an example questionnaire, where the order of reconstructed images relative to their corresponding ground-truth images is randomized, and the participant is required to fill in the last two columns for each reconstructed image given the original image. Participants are asked to rate the reconstructed images in terms of Detail Consistency (DEC) and Overall Quality (OVQ), using a rating scale from 1 to 10. Each questionnaire contains 112 questions and takes approximately 10 minutes to complete. In total, we collected 46 completed questionnaires, resulting in 5,152 individual rating entries. For each model, this corresponds to 368 scoring instances.

To further assess the reliability of human evaluations, we computed the intraclass correlation coefficient (ICC) and Kendall's coefficient of concordance (Kendall's~$W$) over the 1--10 ratings. The two-way random-effects ICC for absolute agreement (ICC(2,1)) is 0.39 and the two-way mixed-effects ICC for consistency (ICC(3,1)) is 0.49, indicating that raters show a reasonably consistent scoring pattern across samples, while Kendall's~$W$ reaches 0.49, reflecting a coherent ranking of samples among different raters. Overall, these metrics suggest that the human ratings exhibit a sufficient level of agreement, and we therefore regard the subjective evaluation as reliable.
Fig.~\ref{fig:seven_models} shows the score distributions of different models averaged between all the raters. We notice our model is more concentrated on the higher scores compared with other methods, indicating the rating result is reliable.

\begin{table}[t]
  \centering
  \caption{Example questionnaire for image reconstruction evaluation.
  Participants need to fill in the last two columns for each reconstructed image given the original image.}
  \label{tab:img_recon_eval}
  \begin{tabular}{l l c c}
    \toprule
    Original image & Reconstructed image & OVQ & DEC  \\
    \midrule
    img\_0001.png & rec\_img\_0001.png & 6 & 5 \\
    img\_0002.png & rec\_img\_0002.png & 5 & 5 \\
    img\_0003.png & rec\_img\_0003.png & 7 & 6 \\
    \dots & \dots & \dots & \dots \\
    \bottomrule
  \end{tabular}

\end{table}

\section{Extended Experimental Results}
\label{app:results}

In this section, we provide additional quantitative and qualitative results that complement the main experiments.

\FloatBarrier
\subsection{Frequency-Spectrum Analysis of DIFF-AE}
\label{app:frequency_analysis}

We train KL-VAE and DIFF-AE on ImageNet under a matched protocol.
Tab.~\ref{tab:klvae-diffae} presents quantitative reconstruction metrics for different tokenizers, and Fig.~\ref{fig:fre} (a) and (b) provides qualitative comparisons.
The results surface the reconstruction fidelity issues discussed in the theoretical analysis above.
Across configurations, KL-VAE reconstructions still exhibit residual fine-detail inconsistencies.
By contrast, DIFF-AE attains comparable perceptual quality while raising fidelity, with PSNR-5k increasing from 28.28 to 30.20.

\par\begingroup
\noindent\textbf{Controlled decoding objectives.}
\label{app:controlled_decoder}
To separate the effect of the decoding objective from decoder architecture,
we compare convolutional and U-Net decoders under otherwise matched settings
(Tab.~\ref{tab:controlled_decoder}). With $\ell_2$ training, replacing the
convolutional decoder with a U-Net changes PSNR only from 28.98 to 29.02.
Using flow matching with the same U-Net instead yields a PSNR of 30.04
and reduces rFID-5k from 8.74 to 2.83, even with single-step decoding.
This supports a benefit of diffusion-based decoding beyond the architectural
change alone.
\par\endgroup

\begin{table}[t]
    \centering
    \small
    \setlength{\tabcolsep}{5pt}
    \begin{tabular}{lcc}
        \toprule
        Decoder & PSNR-5k$\uparrow$ & rFID-5k$\downarrow$ \\
        \midrule
        Conv + $\ell_2$     & 28.98 & 8.78 \\
        U-Net + $\ell_2$    & 29.02 & 8.74 \\
        U-Net + FM (1-step) & \textbf{30.04} & \textbf{2.83} \\
        \bottomrule
    \end{tabular}
    \caption{\textbf{Controlled comparison of decoding objectives.}
    Decoder architecture and training objective are varied under otherwise
    matched settings. FM denotes flow matching.}
    \label{tab:controlled_decoder}
\end{table}

\begin{figure}[t]
    \centering
    \includegraphics[width=\linewidth]{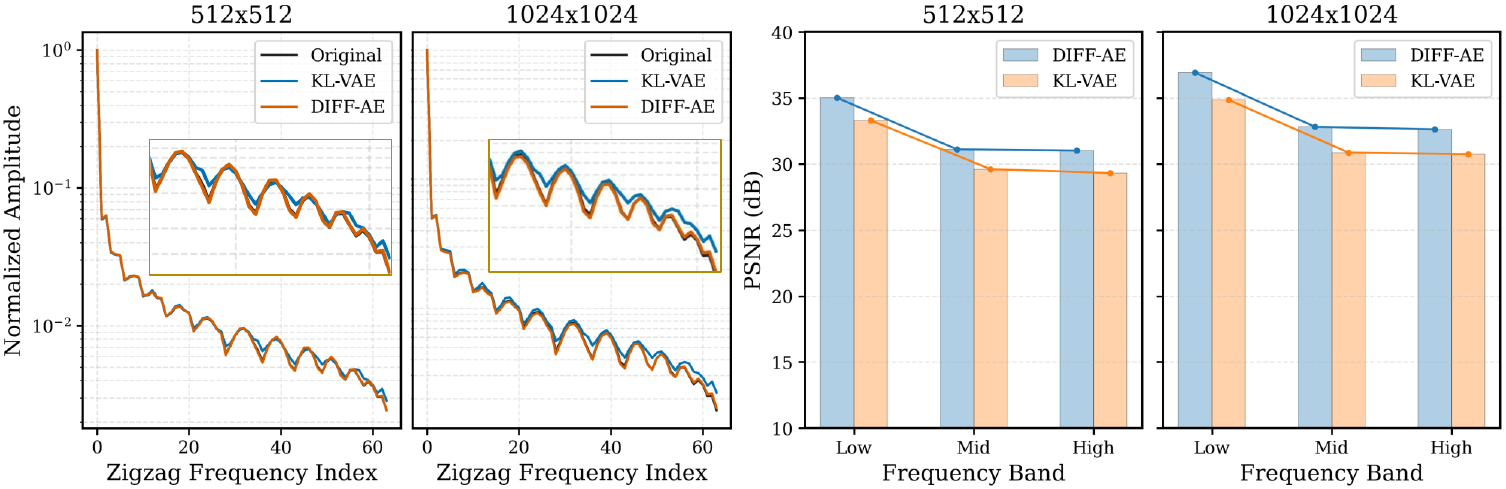}
    \caption{\textbf{Resolution generalization on DIV2K.}
    Frequency profiles (left) and bandwise PSNR (right) are reported at
    $512\times512$ and $1024\times1024$ resolutions. The mid-to-high-frequency
    reconstruction gap of KL-VAE persists at both resolutions, while DIFF-AE
    more closely follows the original frequency profile and achieves higher
    bandwise PSNR.}
    \label{fig:channels}
    \label{fig:resolution-generalization}
\end{figure}

\noindent\textbf{Resolution generalization.}
We further evaluate reconstruction performance on DIV2K at resolutions of
$512\times512$ and $1024\times1024$. DIV2K contains abundant high-frequency
details and therefore provides a challenging test of whether the observed
frequency-domain behavior generalizes beyond the training resolution. We
report frequency profiles and bandwise PSNR to assess both overall spectral
alignment and frequency-specific reconstruction fidelity
(Fig.~\ref{fig:channels}). The results show that the mid-to-high-frequency
reconstruction gap of KL-VAE persists as resolution increases, whereas
DIFF-AE consistently narrows this gap and improves reconstruction fidelity at
both resolutions.

\begin{table}[!ht]
    \centering
    \small
    \footnotesize
    \setlength{\tabcolsep}{6.9pt}

    \caption{\textbf{Reconstruction comparison between KL-VAE and DIFF-AE.} Across different settings, DIFF-AE delivers higher fidelity with comparable perceptual quality.}
    \label{tab:klvae-diffae}
    \vskip -0.1in
    \resizebox{\columnwidth}{!}{%
    \begin{tabular}{l|c|c@{\hskip2pt}c@{\hskip2pt}c}
        \toprule
        \textbf{Tokenizer} & \textbf{Latent} & \textbf{PSNR-5k}$\uparrow$ & \textbf{SSIM-5k}$\uparrow$ & \textbf{rFID-5k}$\downarrow$ \\
        \midrule
        KL\text{-}VAE                 & f16c32 & 28.2774 & 0.8301 & 2.4230 \\
        KL\text{-}VAE w/o GAN         & f16c32 & 29.2673 & 0.8442 & 4.6053 \\
        KL\text{-}VAE (E frz.)        & f16c32 & 28.9988 & 0.8384 & 2.4135 \\
        \rowcolor{yellow!8}DIFF\text{-}AE & f16c32 & 30.2040 & 0.8579 & 2.4254 \\
        \bottomrule
    \end{tabular}%
    }
\end{table}

\newcommand{\apppairboxwidth}{0.95\columnwidth}
\newcommand{\appimghsmall}{0.295\linewidth}
\newcommand{\appimgh}{0.31\linewidth}

\begin{figure}[!t]
    \centering
    \captionsetup{font=small}
    \captionsetup[sub]{font=small}

    \subcaptionbox{KL-VAE\label{fig:pair-klvae}}[\apppairboxwidth]{%
        \raisebox{0.5\dimexpr\appimgh-\appimghsmall\relax}{%
            \includegraphics[height=\appimghsmall]{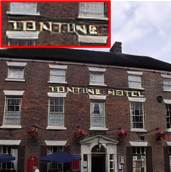}%
        }%
        \hfill
        \includegraphics[height=\appimgh]{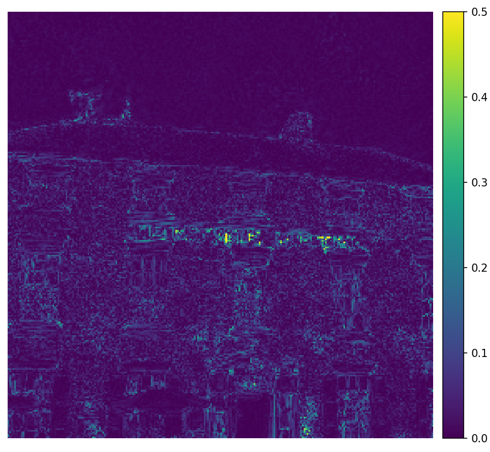}%
        \hfill
        \includegraphics[height=\appimgh]{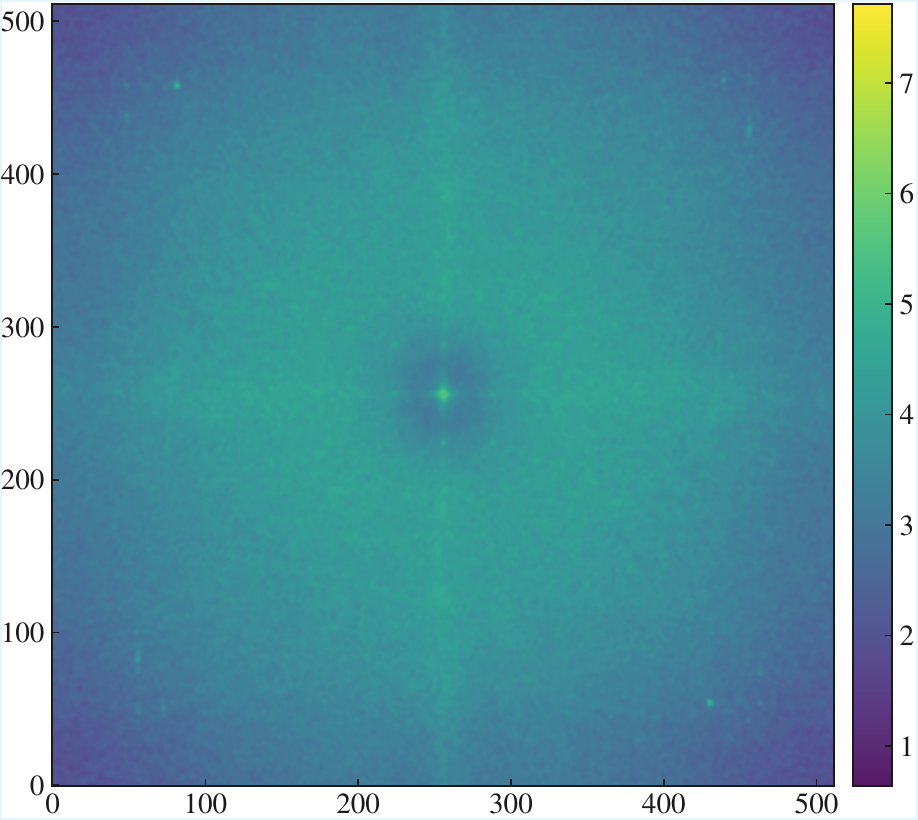}%
    }\\[-0.2em]

    \subcaptionbox{DIFF-AE\label{fig:pair-diffae}}[\apppairboxwidth]{%
        \raisebox{0.5\dimexpr\appimgh-\appimghsmall\relax}{%
            \includegraphics[height=\appimghsmall]{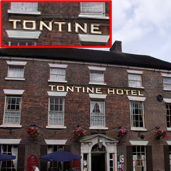}%
        }%
        \hfill
        \includegraphics[height=\appimgh]{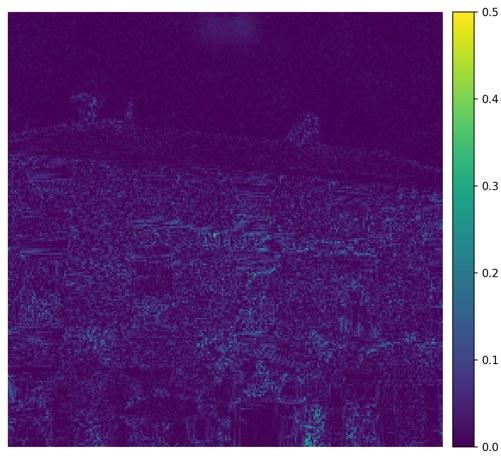}%
        \hfill
        \includegraphics[height=\appimgh]{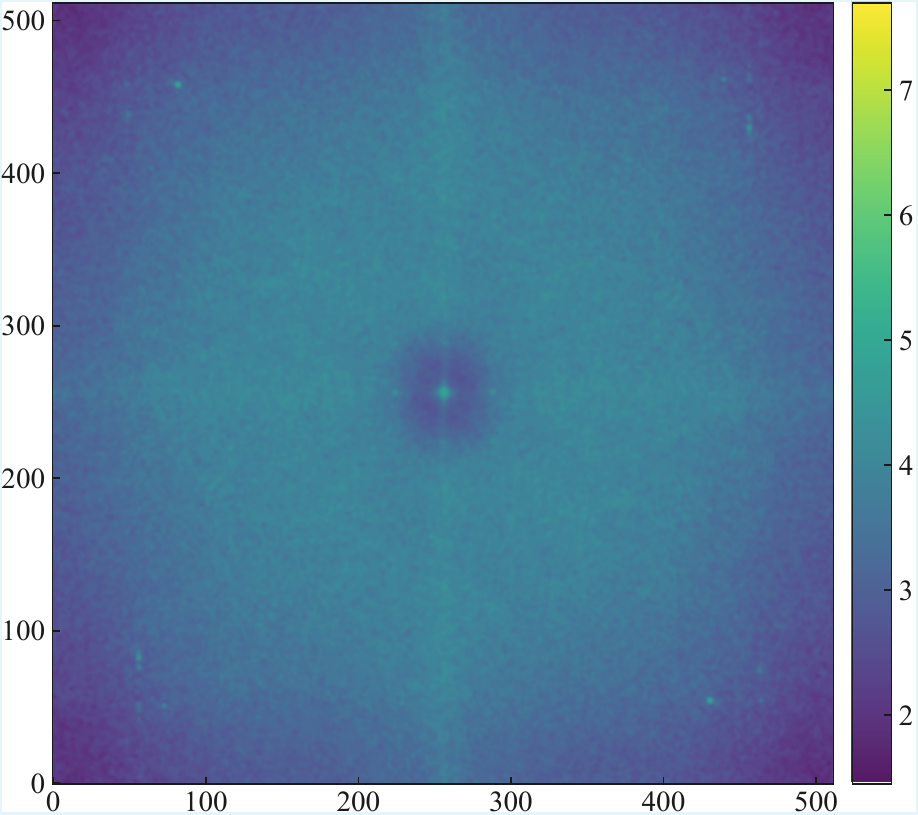}%
    }\\[-0.2em]
    \vspace{-6pt}
    \caption{\textbf{Reconstruction error frequency-domain comparison of KL-VAE and DIFF-AE.}
    For each model, the three panels show (from left to right):
    the RGB images reconstructed by the model, the spatial reconstruction error map for a single image,
    and the Fourier spectrum of reconstruction error aggregated over a batch of images.
    Compared with KL-VAE, DIFF-AE produces error that is visually weaker, especially in the mid--high-frequency bands.}
    \label{fig:vae-diffae-compare}
        \vspace{-12pt}
\end{figure}

To probe this discrepancy, we examined the reconstruction error in the frequency domain for KL-VAE and DIFF-AE (Fig.~\ref{fig:vae-diffae-compare}). Compared with KL-VAE, DIFF-AE shows visibly weaker errors, especially in the mid-to-high-frequency bands. To further quantify the reconstruction differences across frequency bands, we compute the radial energy retention curves and the bandwise PSNR of the reconstructed images, as shown in Fig.~\ref{fig:ret}. We observe that in the low-frequency region, KL-VAE and DIFF-AE are comparable in both retention and bandwise PSNR; however, in the mid-to-high frequencies, KL-VAE exhibits a clear deviation in radial energy retention, and its bandwise PSNR increasingly lags behind that of DIFF-AE.
These results demonstrate that DIFF-AE achieves superior reconstruction across the entire frequency spectrum, consistent with our theoretical analysis.

\FloatBarrier

\begin{table}[t]
    \centering
    \small
    \setlength{\tabcolsep}{4.5pt}
    \caption{Tokenizer efficiency and reconstruction performance.}
    \label{tab:tokenizer_efficiency}
    \begin{tabular}{lcccccc}
        \toprule
        \textbf{Tokenizer} & \textbf{Params} & \textbf{N} & \textbf{image/s} & \textbf{rFID}$\downarrow$ & \textbf{PSNR}$\uparrow$ \\
        \midrule
        SD\text{-}VAE              & 47M  & 1  & 707 & 0.61 & 26.04 \\
        VAVAE                      & 40M  & 1  & 1164 & 0.28 & 26.30 \\
        SSDD (M)                   & 48M  & 1  & 357 & 0.42 & 24.83 \\
        $\varepsilon$\text{-}VAE\text{-}SD (M) & 49M  & 3  & 134 & 0.47 & 27.65 \\
        DITO\text{-}XL             & 553M & 50 & 1   & 0.78 & 24.10 \\
        DIFF\text{-}AE             & 50M  & 8  & 48  & 0.29 & 29.83 \\
        DIFF\text{-}AE (U-ViT)     & 50M  & 1  & 364 & 0.32 & 29.43 \\
        DIFF\text{-}AE (Unet)     & 50M  & 1  & 1194 & 0.33 & 28.94 \\
        \bottomrule
    \end{tabular}
\end{table}

\begin{figure}
    \centering
    \includegraphics[width=1\linewidth]{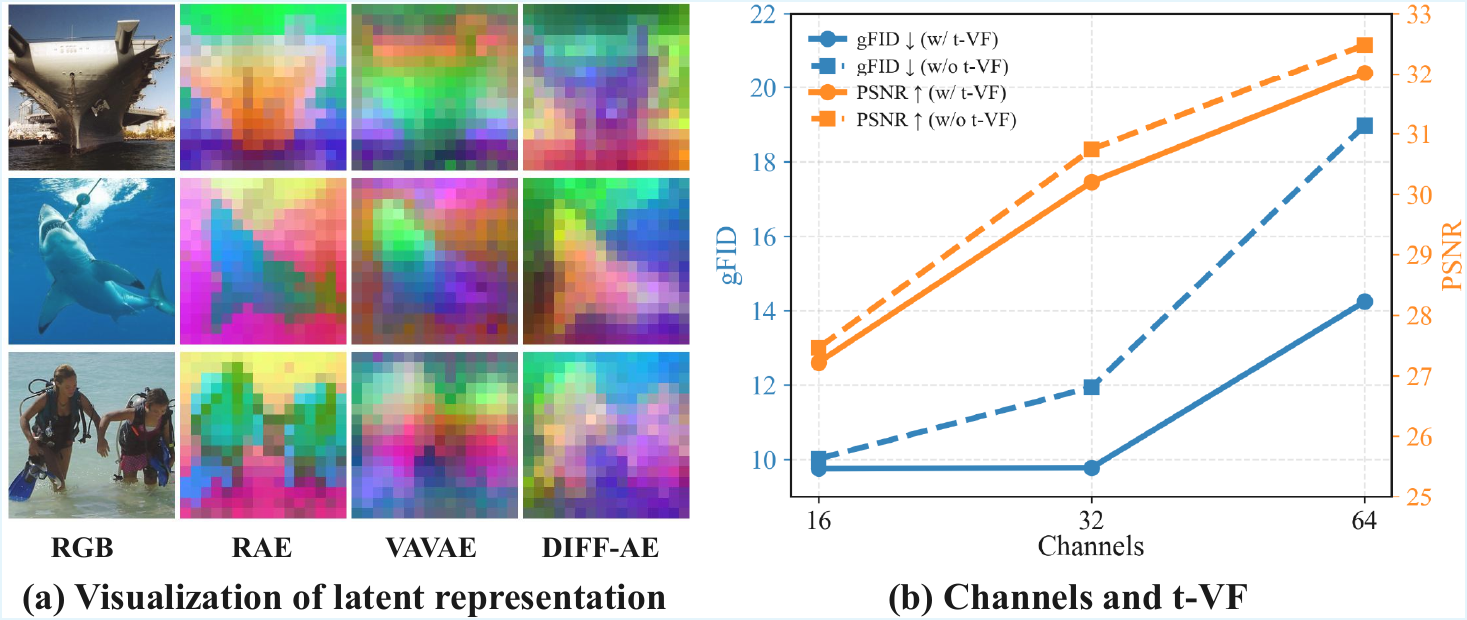}
    \caption{\textbf{(a) Visualization of latent representation.} we visualize the latent representations of different tokenizers. Compared with RAE and VAVAE, whose latent representations are relatively smooth, DIFF-AE produces latents with richer spatial structures, sharper transitions, and more localized high-frequency patterns. \textbf{(b) Channels and t-VF.} We report the effect of t-VF across channel sizes. As channels increase, t-VF provides a clearer generation gain over the no–t-VF baseline.}
    \label{fig:latent_grid}
\end{figure}

\begin{table}[t]
    \centering
    \small
    \setlength{\tabcolsep}{3pt}
    \renewcommand{\arraystretch}{1.05}

    \caption{\textbf{Efficiency comparison.}}
    \label{tab:tokenizers}

    \begin{tabularx}{\columnwidth}{
        @{}
        >{\raggedright\arraybackslash}X
        cccc
        @{}
    }
        \toprule
        \multirow{2}{*}{\textbf{Method}} &
        \multirow{2}{*}{\textbf{Resolution}} &
        \multirow{2}{*}{\textbf{PSNR}$\uparrow$} &
        \multicolumn{2}{c}{\textbf{Throughput}$\uparrow$} \\
        \cmidrule(lr){4-5}
        & & & \textbf{Dec.} & \textbf{Pipe.} \\
        \midrule

        \multirow{2}{*}{KL-VAE}
        & 256 & 26.68 & 1220 & 26.79 \\
        & 512 & 27.94 & 254 & 6.92 \\

        \addlinespace[1pt]

        \multirow{2}{*}{DIFF-AE (U-ViT)}
        & 256 & 29.43 & 364 & 25.49 \\
        & 512 & 30.83 & 82 & 6.84 \\

        \addlinespace[1pt]

        \rowcolor{yellow!8}
        & 256 & 28.94 & 1194 & 26.78 \\
        \rowcolor{yellow!8}
        \multirow{-2}{*}{DIFF-AE (UNet)}
        & 512 & 30.01 & 249 & 6.92 \\

        \bottomrule
    \end{tabularx}
\end{table}

\begin{table}[t]
    \centering
    \small
    \setlength{\tabcolsep}{3pt}
    \caption{Ablation study on schedules of t-LPIPS and t-VF.}
    \label{tab:tlpips_tvf_schedules}
    \begin{tabular}{ccccccccc}
        \toprule
        \multicolumn{3}{c}{t-LPIPS} &
        \multicolumn{3}{c}{t-VF} &
        \multirow{2}{*}{PSNR-5k$\uparrow$} &
        \multirow{2}{*}{rFID-5k$\downarrow$} &
        \multirow{2}{*}{gFID-10k$\downarrow$} \\
        \cmidrule(lr){1-3} \cmidrule(lr){4-6}
        lin & cos & exp & lin & cos & exp & & & \\
        \midrule
          &   &   &   &   &   & 31.226 & 5.4199 & 16.74 \\
        \checkmark &   &   &   &   &   & 29.183 & 2.4053 & 12.02 \\
          & \checkmark &   &   &   &   & 29.423 & 2.4046 & 11.92 \\
          &   & \checkmark &   &   &   & 30.740 & 2.4058 & 11.94 \\
          &   & \checkmark & \checkmark &   &   & 30.001 & 2.4785 & 10.27 \\
          &   & \checkmark &   & \checkmark &   & 29.894 & 2.4786 & 10.01 \\
          &   & \checkmark &   &   & \checkmark & 30.204 & 2.4254 & 9.78 \\
        \bottomrule
    \end{tabular}
\end{table}

\subsection{Computational Cost and Efficiency}
\label{app:efficiency}

\noindent\textbf{Efficiency.}
We provide a detailed efficiency comparison
in Tab.~\ref{tab:tokenizers}. To reduce the cost of multi-step diffusion
decoding, we evaluate distilled one-step DIFF-AE variants equipped with U-ViT
and UNet decoders. The UNet-based variant achieves decoder throughput close to
that of KL-VAE at both resolutions while maintaining substantially higher
reconstruction fidelity. Moreover, decoder execution constitutes only a small
fraction of the end-to-end generation cost, as reflected by the nearly
identical pipeline throughput. These results demonstrate a practical
fidelity--efficiency trade-off. Since DIFF-AE is built on a diffusion decoder,
it can also directly benefit from future advances in diffusion acceleration.

In Tab.~\ref{tab:tokenizer_efficiency}, we additionally report a broader comparison across different tokenizers. After distillation to a single-step U-ViT decoder, DIFF\text{-}AE attains the highest throughput among the diffusion-based autoencoders while preserving strong reconstruction fidelity. Although this U-ViT variant remains slower than KL\text{-}VAE--based autoencoders, our primary goal is to leverage diffusion decoding to close the mid–high-frequency reconstruction gap of KL\text{-}VAEs rather than to optimize raw throughput. Under a comparable parameter budget, DIFF\text{-}AE substantially improves reconstruction fidelity by addressing this gap. We view inference efficiency as a largely orthogonal consideration, and expect that ongoing progress in the diffusion model community on fast solvers and model compression will further reduce this overhead in the near future.

\noindent\textbf{One-step decoder.}
We further provide a qualitative comparison between the distilled one-step
decoder and the original multi-step decoder in
Fig.~\ref{fig:one-step-decoding}. Although reducing the decoding trajectory to
a single step leads to a modest loss of high-frequency detail, the distilled
decoder preserves the overall image structure and most fine-grained content,
while still reconstructing local details more faithfully than the KL-VAE-based
baselines. Together with Tab.~\ref{tab:tokenizer_efficiency}, this comparison
shows that decoder distillation substantially improves inference efficiency
while retaining strong reconstruction quality.

\begin{center}
    \begin{minipage}{\linewidth}
        \centering
        \includegraphics[width=\linewidth]{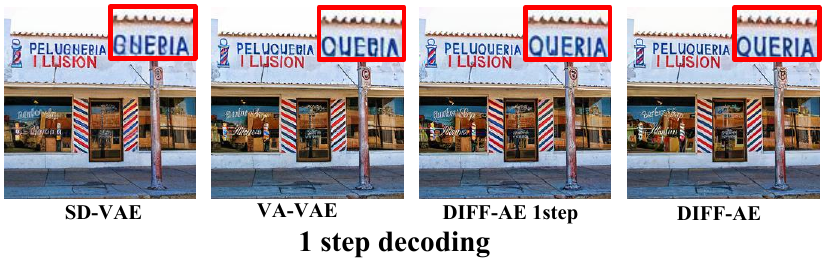}
        \captionof{figure}{\textbf{Qualitative comparison of one-step and multi-step decoding.}
        From left to right, we show reconstructions from SD-VAE, VA-VAE, the
        distilled one-step DIFF-AE, and the original multi-step DIFF-AE. The
        one-step decoder loses a small amount of high-frequency detail relative
        to its multi-step counterpart, but remains more faithful than the
        KL-VAE-based baselines.}
        \label{fig:one-step-decoding}
    \end{minipage}
\end{center}

\begin{figure}[t]
    \centering
    \includegraphics[width=\linewidth]{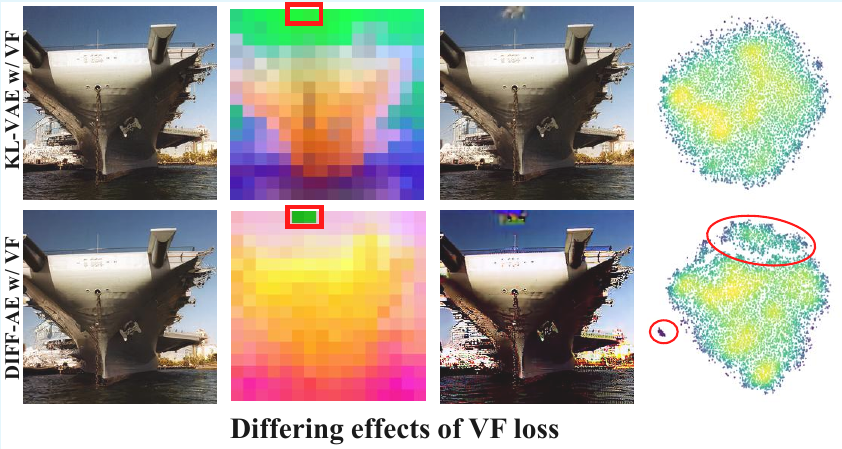}
    \caption{\textbf{Differing effects of VF regularization on KL-VAE and DIFF-AE.}
    From left to right, we show the input image, the latent representation with
    the perturbed region highlighted, the resulting reconstruction, and the
    latent distribution. Under standard VF regularization, DIFF-AE concentrates
    information in localized latent regions and is substantially more sensitive
    to perturbations than KL-VAE, producing both local corruption and a global
    appearance shift. Its fragmented latent distribution further increases the
    difficulty of downstream generative modeling.}
    \label{fig:app-vf-regularization}
\end{figure}

\subsection{Latent Spatial Structure}
\label{app:latent}
In Fig.~\ref{fig:latent_grid} (a), we further visualize the latent representations of different tokenizers. We observe that the latents of RAE and VAVAE are relatively smooth, with large homogeneous regions and attenuated local variation. In contrast, the DIFF-AE latents exhibit much richer spatial structure, with sharper transitions and more localized high-frequency patterns. These PCA visualizations corroborate the discussion in the main paper: diffusion-based decoding encourages DIFF-AE to encode more fine-grained image information in the latent space, resulting in higher reconstruction fidelity but a less regularized and harder-to-model latent distribution for downstream generators.

\subsection{Ablation Studies}
\label{app:ablations}

\noindent\textbf{Effect of VF regularization.}
The latent visualizations reveal a localized concentration of information. We
attribute this behavior to a conflict between the smoothing imposed by the
standard VF objective and the high-frequency reconstruction demanded during the
late denoising stages of diffusion decoding. To examine its consequences, we
perturb these concentrated regions in DIFF-AE and the spatially corresponding
tokens in the KL-VAE latent representation (Fig.~\ref{fig:app-vf-regularization}). DIFF-AE with
standard VF is markedly more sensitive to such perturbations: the resulting
latent errors are amplified during decoding, causing not only local corruption
around the perturbed tokens but also a global shift in the reconstructed image.
Moreover, its latent distribution becomes fragmented, making downstream
generative modeling more difficult and degrading generation quality. In
contrast, t-VF alleviates this information concentration, produces a more
structured latent space, and improves downstream generation performance.

\noindent\textbf{Schedules of t-LPIPS and t-VF.}
We provide additional ablation studies on the choice of diffusion-step-aware schemes for $\alpha_t$ and $\beta_t$. Specifically, we compare the linear, cosine, and exponential schedules under the same training and evaluation protocols as in the main paper, as summarized in Tab.~\ref{tab:tlpips_tvf_schedules}.
The results consistently confirm the trend observed in the main paper: the exponential schedule yields the best overall performance, offers a more favorable trade-off between reconstruction fidelity and perceptual quality than the linear and cosine variants, and further leads to improved downstream generative performance, which justifies our use of the exponential schedule in all main experiments.

\par\begingroup
\noindent\textbf{Effect of loss scaling.}
To distinguish timestep dependence from a simple reduction in average
schedule weight, we also evaluate constant-weight LPIPS and VF baselines.
Uniform averaging of the exponential schedule in
Eq.~\ref{eq:lpips-exp-inc} gives
\begin{equation}
\label{eq:mean_schedule_weight}
\bar{w}_{\exp}
=\int_0^1\alpha_{\exp}(t)\,dt
=\frac{1}{k}-\frac{1}{e^k-1},
\end{equation}
which is approximately $0.23$ for $k=4$. We use this constant in the
scale-matched controls. This matches the schedule mean, rather than the
effective gradient magnitude after adaptive balancing.
As shown in Tab.~\ref{tab:loss_scale_ablation}, DIFF-AE achieves higher
PSNR and lower gFID than both controls, supporting a contribution from
timestep-dependent weighting beyond average schedule scaling.
\par\endgroup

\begin{table}[t]
    \centering
    \small
    \setlength{\tabcolsep}{6pt}
    \begin{tabular}{lcc}
        \toprule
        Method & PSNR-5k$\uparrow$ & gFID-10k$\downarrow$ \\
        \midrule
        Scale-matched VF    & 29.42 & 10.52 \\
        Scale-matched LPIPS & 28.96 & 10.46 \\
        DIFF-AE             & \textbf{30.20} & \textbf{9.78} \\
        \bottomrule
    \end{tabular}
    \caption{\textbf{Loss-scale control.}
    Constant schedule weights of $0.23$ match the mean of the exponential
    schedule. Step-aware objectives yield a better reconstruction--generation
    balance than these controls.}
    \label{tab:loss_scale_ablation}
\end{table}

\subsection{Qualitative Visual Comparisons}
\label{app:qualitative_comparisons}

\begin{figure*}[htbp]
  \centering
  \setlength{\tabcolsep}{2pt}
  \renewcommand{\arraystretch}{0}

  \newcommand{\onerow}[1]{%
    \includegraphics[width=0.11\textwidth]{compare_car/a#1.png} &
    \includegraphics[width=0.11\textwidth]{compare_car/b#1.png} &
    \includegraphics[width=0.11\textwidth]{compare_car/c#1.png} &
    \includegraphics[width=0.11\textwidth]{compare_car/d#1.png} &
    \includegraphics[width=0.11\textwidth]{compare_car/e#1.png} &
    \includegraphics[width=0.11\textwidth]{compare_car/f#1.png} &
    \includegraphics[width=0.11\textwidth]{compare_car/g#1.png} &
    \includegraphics[width=0.11\textwidth]{compare_car/h#1.png}%
  }

  \begin{tabular}{*{8}{c}}
    \small GT & \small RAE & \small SSDD & \small DC-AE &
    \small SoftVQ & \small SD\text{-}VAE$^{\dagger}$ & \small VAVAE & \small DIFF-AE \\[4pt]
    \onerow{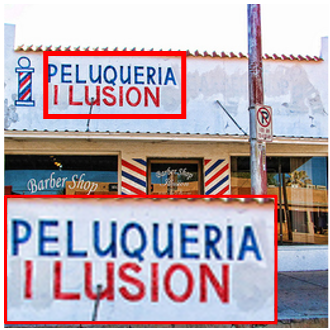}  \\[2pt]
    \onerow{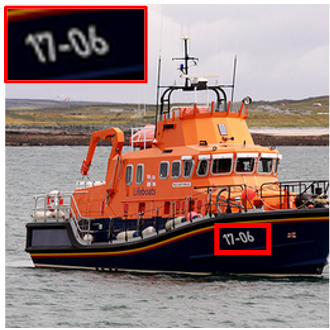}  \\[2pt]
    \onerow{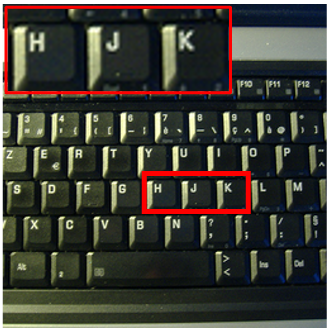}  \\[2pt]
    \onerow{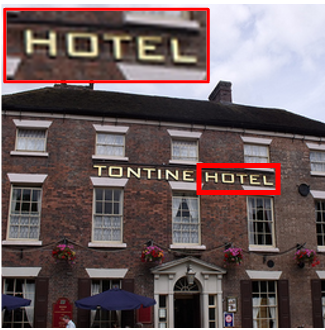}  \\[2pt]
    \onerow{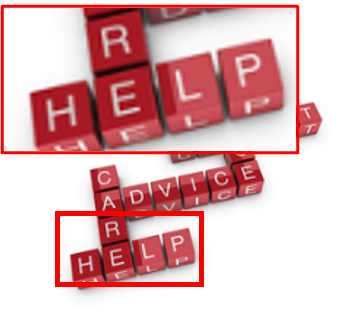}  \\[2pt]
    \onerow{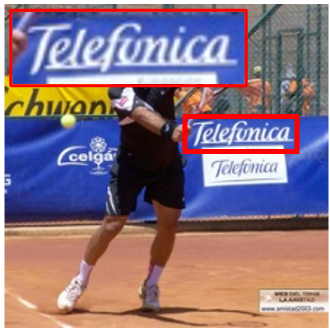}  \\[2pt]
    \onerow{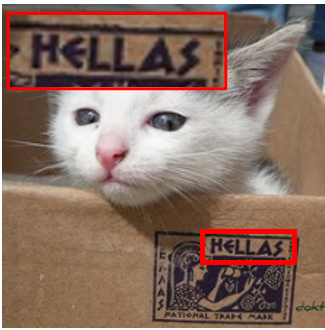}  \\[2pt]
    \onerow{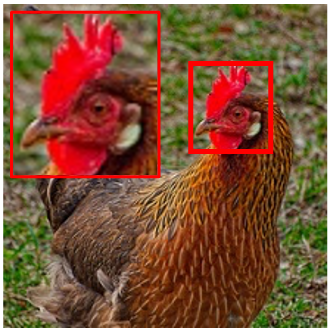}  \\[2pt]
    \onerow{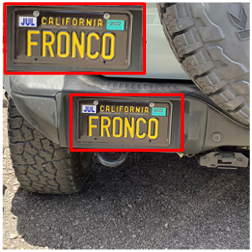} \\[2pt]
    \onerow{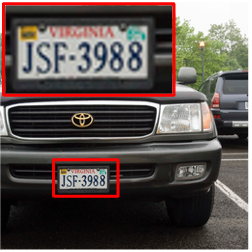} \\
  \end{tabular}

  \caption{\textbf{Qualitative Reconstruction Results of Different Models.} ${\dagger}$: trained on a larger dataset.
}
  \label{fig:con_1}
  \vspace{2mm}
\end{figure*}

\begin{figure*}[htbp]
  \centering
  \setlength{\tabcolsep}{2pt}
  \renewcommand{\arraystretch}{0}

  \newcommand{\onerowface}[1]{%
    \includegraphics[width=0.11\textwidth]{compare_face/a#1.png} &
    \includegraphics[width=0.11\textwidth]{compare_face/b#1.png} &
    \includegraphics[width=0.11\textwidth]{compare_face/c#1.png} &
    \includegraphics[width=0.11\textwidth]{compare_face/d#1.png} &
    \includegraphics[width=0.11\textwidth]{compare_face/e#1.png} &
    \includegraphics[width=0.11\textwidth]{compare_face/f#1.png} &
    \includegraphics[width=0.11\textwidth]{compare_face/g#1.png} &
    \includegraphics[width=0.11\textwidth]{compare_face/h#1.png}%
  }

  \begin{tabular}{*{8}{c}}
    \small GT & \small RAE & \small SSDD & \small DC-AE &
    \small SoftVQ & \small SD\text{-}VAE$^{\dagger}$ & \small VAVAE & \small DIFF-AE \\[4pt]
    \onerowface{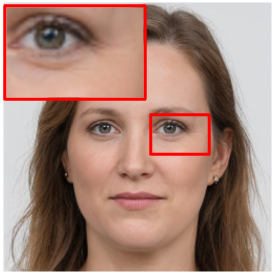} \\[2pt]
    \onerowface{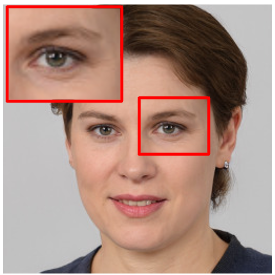} \\[2pt]
    \onerowface{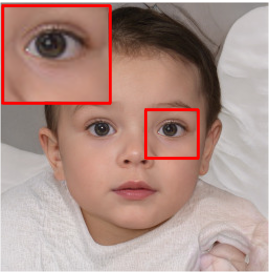} \\[2pt]
    \onerowface{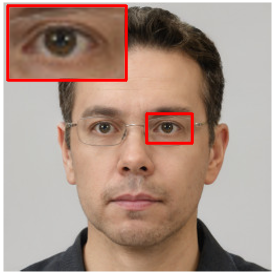} \\[2pt]
    \onerowface{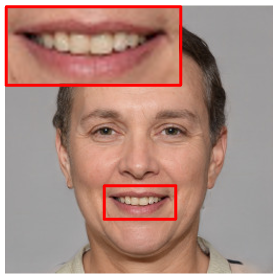} \\[2pt]
    \onerowface{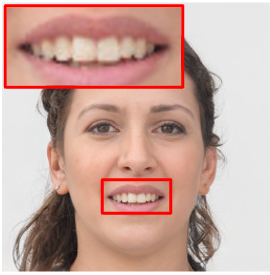} \\[2pt]
    \onerowface{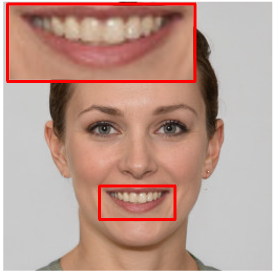} \\
  \end{tabular}

  \caption{\textbf{Qualitative Reconstruction Results of Different Models.} ${\dagger}$: trained on a larger dataset. The superior facial reconstruction performance of SD-VAE can be attributed to its training on large-scale face datasets.
}
  \label{fig:con_3}
\end{figure*}

\begin{figure*}[t]
  \centering
  \setlength{\tabcolsep}{2pt}
  \renewcommand{\arraystretch}{0}

  \newcommand{\onerow}[1]{%
    \includegraphics[width=0.11\textwidth]{compare_car/a#1.png} &
    \includegraphics[width=0.11\textwidth]{compare_car/b#1.png} &
    \includegraphics[width=0.11\textwidth]{compare_car/c#1.png} &
    \includegraphics[width=0.11\textwidth]{compare_car/d#1.png} &
    \includegraphics[width=0.11\textwidth]{compare_car/e#1.png} &
    \includegraphics[width=0.11\textwidth]{compare_car/f#1.png} &
    \includegraphics[width=0.11\textwidth]{compare_car/g#1.png} &
    \includegraphics[width=0.11\textwidth]{compare_car/h#1.png}%
  }

  \begin{tabular}{*{8}{c}}
    \small GT & \small RAE & \small SSDD & \small DC-AE &
    \small SoftVQ & \small SD\text{-}VAE$^{\dagger}$  & \small VAVAE & \small DIFF-AE \\[4pt]
    \onerow{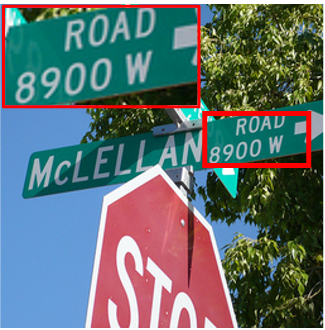}  \\[2pt]
    \onerow{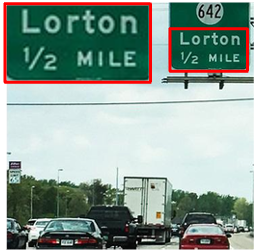}  \\[2pt]
    \onerow{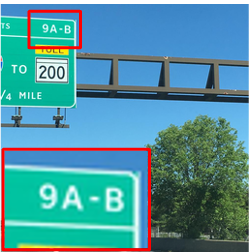}  \\[2pt]
    \onerow{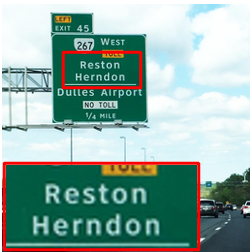}  \\
  \end{tabular}

  \caption{\textbf{Qualitative Reconstruction Results of Different Models.} ${\dagger}$: trained on a larger dataset.
}
  \label{fig:con_2}
\end{figure*}

\begin{figure*}[htbp]
    \centering
    \setlength{\tabcolsep}{2pt}      %
    \renewcommand{\arraystretch}{0}  %

    \resizebox{0.90\textwidth}{!}{%
    \begin{tabular}{ccccccc}
        \includegraphics[width=0.13\textwidth]{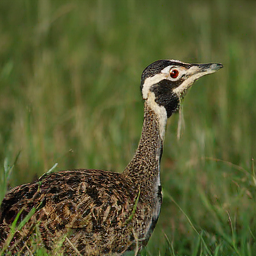} &
        \includegraphics[width=0.13\textwidth]{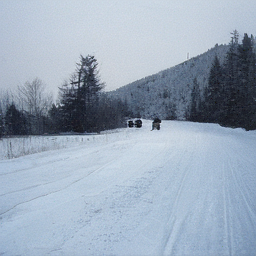} &
        \includegraphics[width=0.13\textwidth]{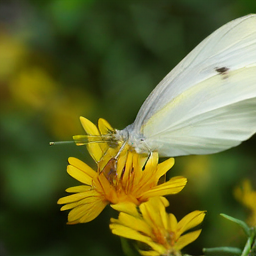} &
        \includegraphics[width=0.13\textwidth]{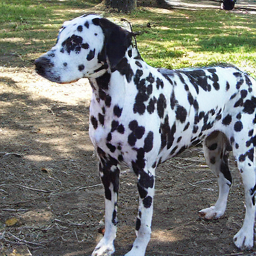} &
        \includegraphics[width=0.13\textwidth]{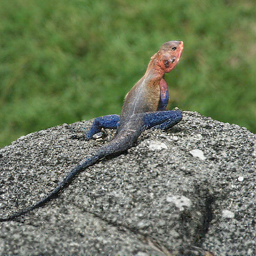} &
        \includegraphics[width=0.13\textwidth]{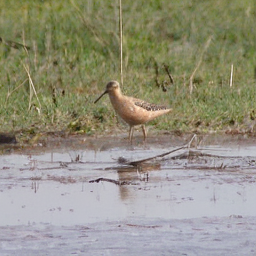} &
        \includegraphics[width=0.13\textwidth]{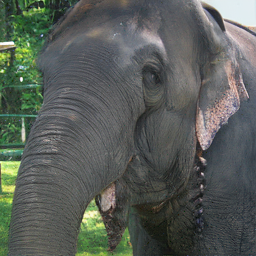} \\
        \includegraphics[width=0.13\textwidth]{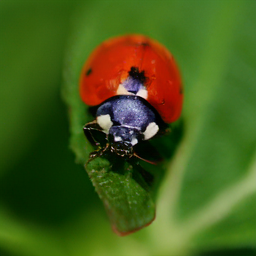} &
        \includegraphics[width=0.13\textwidth]{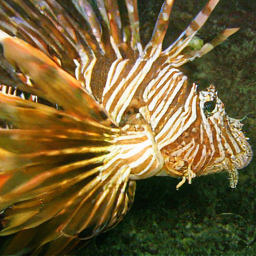} &
        \includegraphics[width=0.13\textwidth]{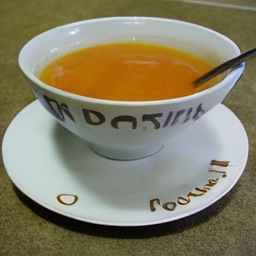} &
        \includegraphics[width=0.13\textwidth]{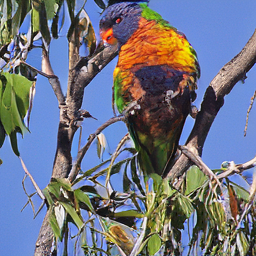} &
        \includegraphics[width=0.13\textwidth]{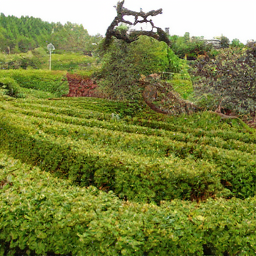} &
        \includegraphics[width=0.13\textwidth]{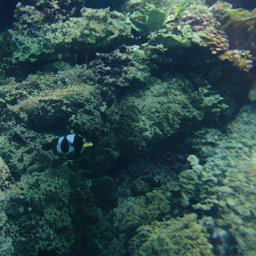} &
        \includegraphics[width=0.13\textwidth]{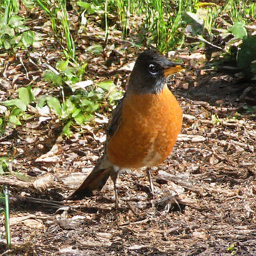} \\
        \includegraphics[width=0.13\textwidth]{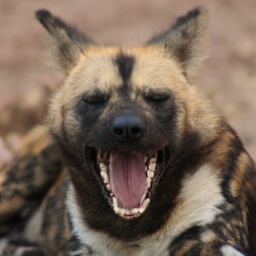} &
        \includegraphics[width=0.13\textwidth]{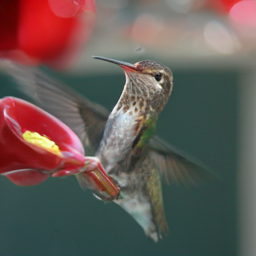} &
        \includegraphics[width=0.13\textwidth]{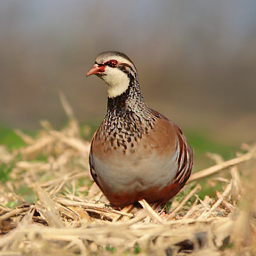} &
        \includegraphics[width=0.13\textwidth]{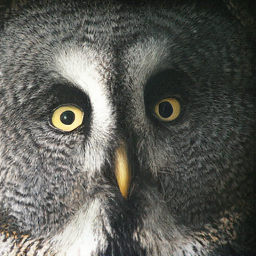} &
        \includegraphics[width=0.13\textwidth]{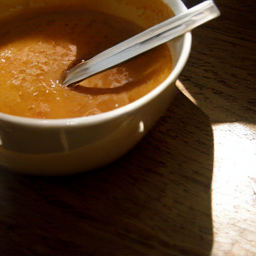} &
        \includegraphics[width=0.13\textwidth]{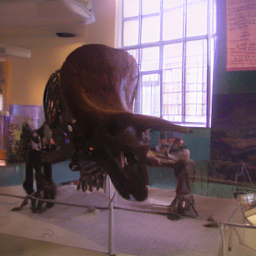} &
        \includegraphics[width=0.13\textwidth]{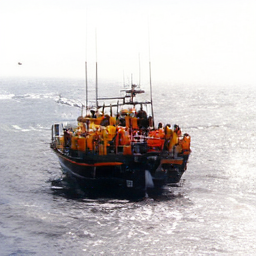} \\
        \includegraphics[width=0.13\textwidth]{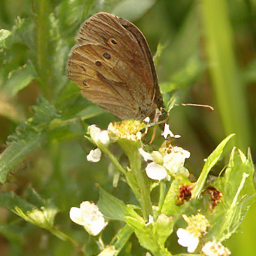} &
        \includegraphics[width=0.13\textwidth]{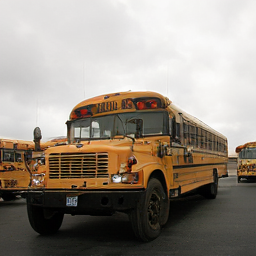} &
        \includegraphics[width=0.13\textwidth]{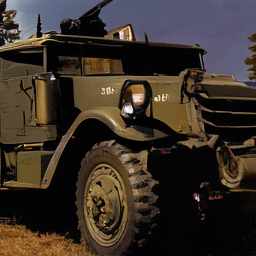} &
        \includegraphics[width=0.13\textwidth]{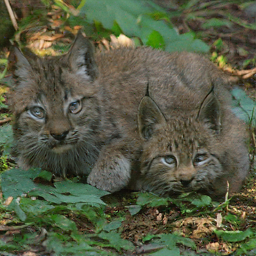} &
        \includegraphics[width=0.13\textwidth]{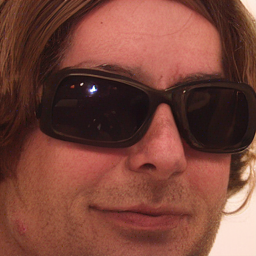} &
        \includegraphics[width=0.13\textwidth]{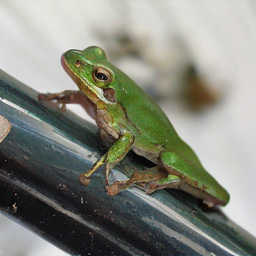} &
        \includegraphics[width=0.13\textwidth]{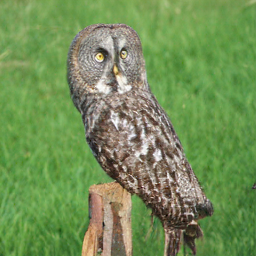} \\
        \includegraphics[width=0.13\textwidth]{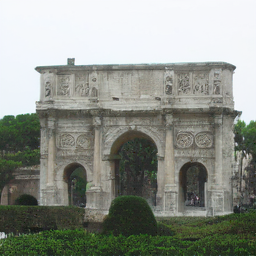} &
        \includegraphics[width=0.13\textwidth]{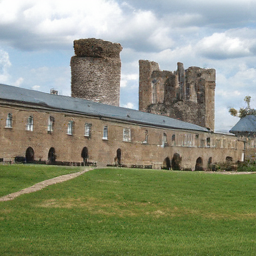} &
        \includegraphics[width=0.13\textwidth]{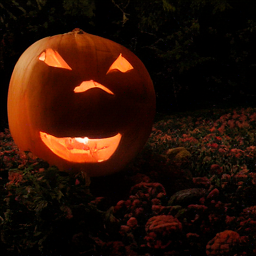} &
        \includegraphics[width=0.13\textwidth]{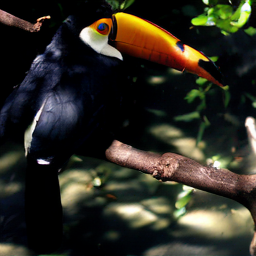} &
        \includegraphics[width=0.13\textwidth]{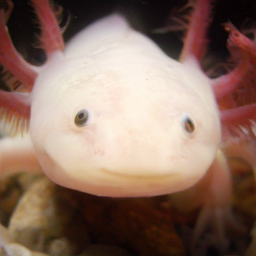} &
        \includegraphics[width=0.13\textwidth]{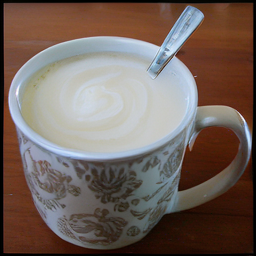} &
        \includegraphics[width=0.13\textwidth]{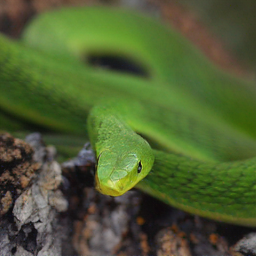} \\
        \includegraphics[width=0.13\textwidth]{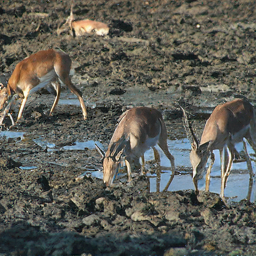} &
        \includegraphics[width=0.13\textwidth]{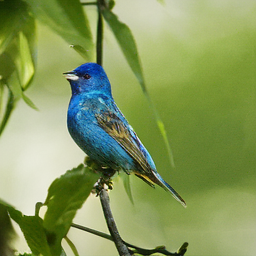} &
        \includegraphics[width=0.13\textwidth]{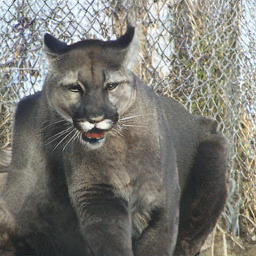} &
        \includegraphics[width=0.13\textwidth]{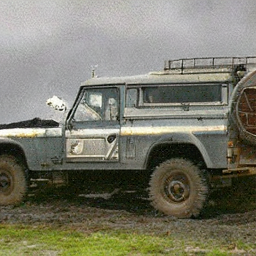} &
        \includegraphics[width=0.13\textwidth]{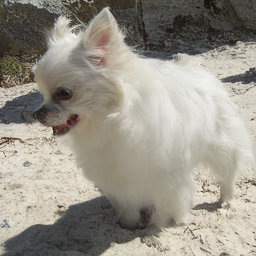} &
        \includegraphics[width=0.13\textwidth]{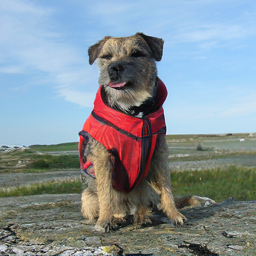} &
        \includegraphics[width=0.13\textwidth]{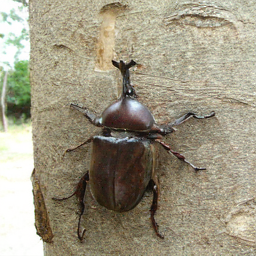} \\
        \includegraphics[width=0.13\textwidth]{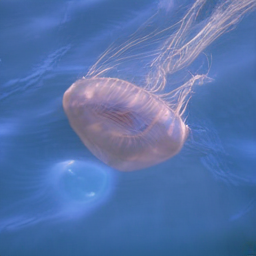} &
        \includegraphics[width=0.13\textwidth]{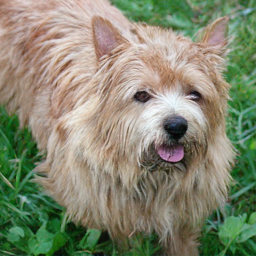} &
        \includegraphics[width=0.13\textwidth]{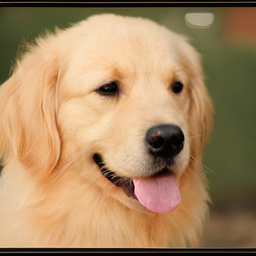} &
        \includegraphics[width=0.13\textwidth]{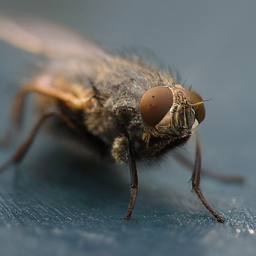} &
        \includegraphics[width=0.13\textwidth]{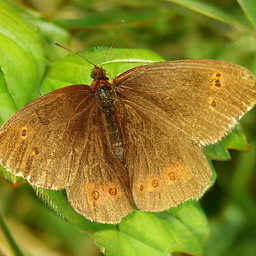} &
        \includegraphics[width=0.13\textwidth]{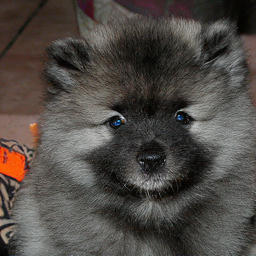} &
        \includegraphics[width=0.13\textwidth]{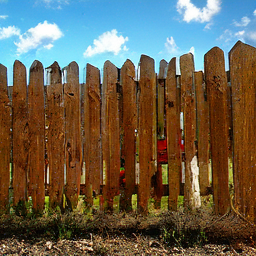} \\
        \includegraphics[width=0.13\textwidth]{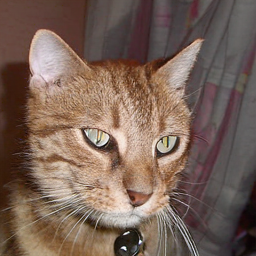} &
        \includegraphics[width=0.13\textwidth]{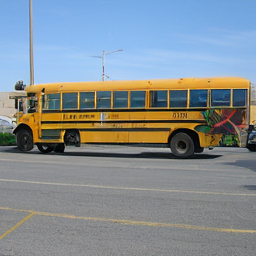} &
        \includegraphics[width=0.13\textwidth]{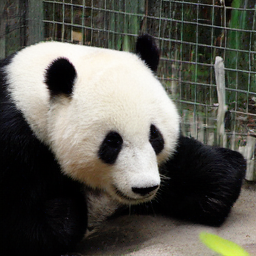} &
        \includegraphics[width=0.13\textwidth]{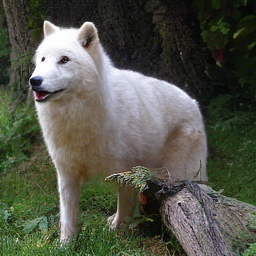} &
        \includegraphics[width=0.13\textwidth]{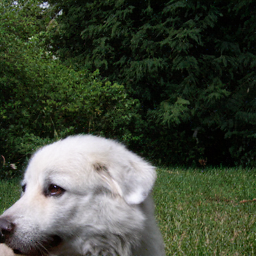} &
        \includegraphics[width=0.13\textwidth]{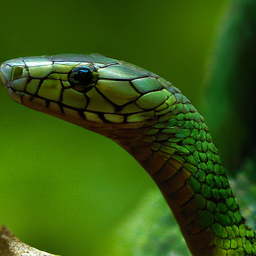} &
        \includegraphics[width=0.13\textwidth]{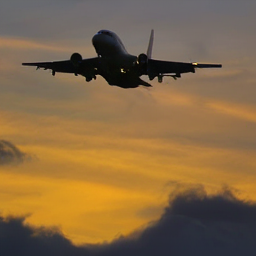} \\
        \includegraphics[width=0.13\textwidth]{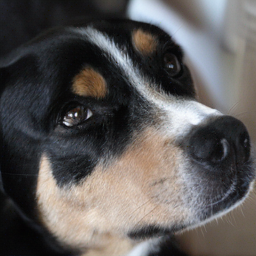} &
        \includegraphics[width=0.13\textwidth]{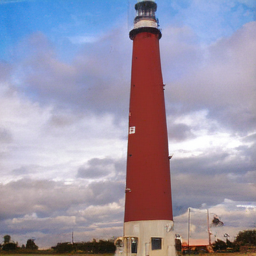} &
        \includegraphics[width=0.13\textwidth]{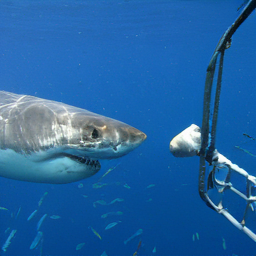} &
        \includegraphics[width=0.13\textwidth]{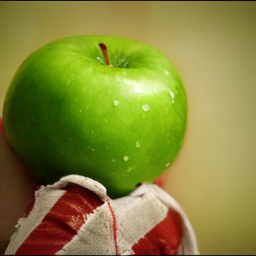} &
        \includegraphics[width=0.13\textwidth]{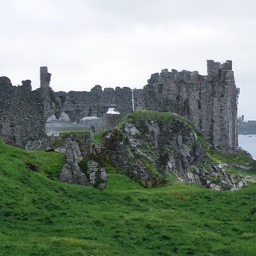} &
        \includegraphics[width=0.13\textwidth]{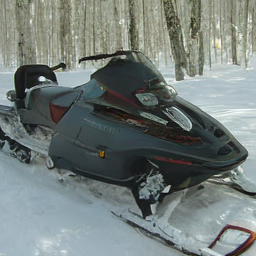} &
        \includegraphics[width=0.13\textwidth]{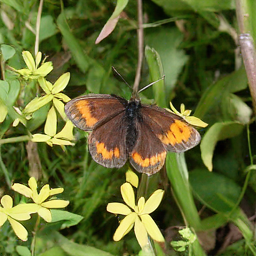} \\
        \includegraphics[width=0.13\textwidth]{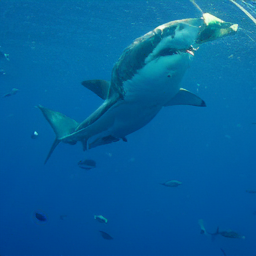} &
        \includegraphics[width=0.13\textwidth]{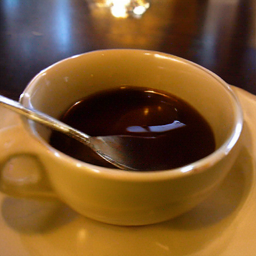} &
        \includegraphics[width=0.13\textwidth]{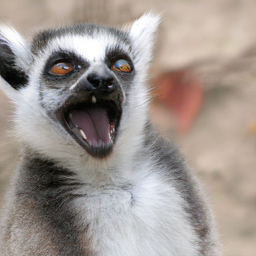} &
        \includegraphics[width=0.13\textwidth]{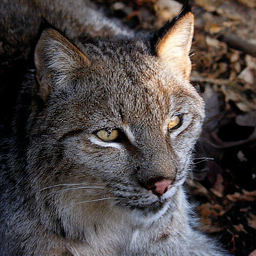} &
        \includegraphics[width=0.13\textwidth]{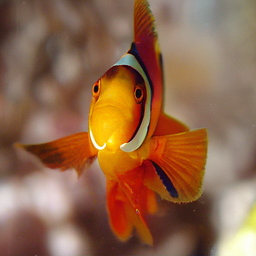} &
        \includegraphics[width=0.13\textwidth]{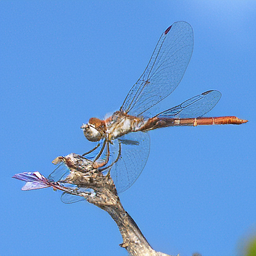} &
        \includegraphics[width=0.13\textwidth]{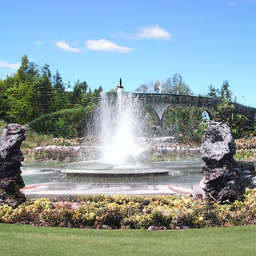} \\

    \end{tabular}%
    }

    \caption{Visualization of proposed DIFF-AE together with LightningDiT-XL trained on ImageNet 256 × 256.}
    \label{fig:gen_grid}
\end{figure*}

Detailed qualitative reconstruction comparisons are provided in
Figs.~\ref{fig:con_1},~\ref{fig:con_3}, and~\ref{fig:con_2}.
Additional ImageNet generation results using DIFF-AE and LightningDiT-XL
are shown in Fig.~\ref{fig:gen_grid}.

\end{document}